\documentclass{iopjournal}
\usepackage{natbib}
\usepackage[utf8]{inputenc} % allow utf-8 input
\usepackage[T1]{fontenc}    % use 8-bit T1 fonts
\usepackage{hyperref}       % hyperlinks
\usepackage{url}            % simple URL typesetting
\usepackage{booktabs}       % professional-quality tables
\usepackage{amsfonts}       % blackboard math symbols
\usepackage{nicefrac}       % compact symbols for 1/2, etc.
\usepackage{tabularx} % Add this to your preamble

\usepackage{microtype}      % microtypography
\usepackage{xcolor}         % colors
\usepackage[section]{placeins} % floats stay in their section

\usepackage{graphicx}
\usepackage{tikz}
\usepackage{lmodern}

\fancyhfoffset[L]{0pt}
\renewcommand{\headrulewidth}{0pt}
\renewcommand{\articletype}[1]{}

\begin{document}

\articletype{Paper} %	 e.g. Paper, Letter, Topical Review...

\title{Tokenized Neural Fields: Structured Representations of Continuous Signals}

\author{Azmi Haider$^{1,*}$\orcid{0000-0003-4064-011X}, Dan Rosenbaum$^2$\orcid{0009-0008-9558-3195}}

\affil{$^1$Department of Computer Science, University of Haifa}

\affil{$^2$Department of Computer Science, University of Haifa}

\affil{$^*$Author to whom any correspondence should be addressed.}

\email{$^1$ahaide03@campus.haifa.ac.il, $^2$danro@cs.haifa.ac.il }


\begin{abstract}
We introduce Tokenized Neural Fields (TNF), a unified framework for representing continuous signals through a compact set of learnable tokens. The tokens are optimized against a shared coordinate-conditioned decoder. Unlike encoder-based pipelines or global latent codes, TNF provides a structured tokenization in which tokens interact with coordinate queries via cross-attention. By learning tokens directly through gradient-based optimization rather than from fixed grids or patches, TNF naturally handles the sparse, scattered, non-uniform observation regimes that are characteristic of scientific data. We validate TNF across 1D functions, 2D physical fields (Navier-Stokes fluid dynamics and simulated black-hole imaging), ERA5 weather reanalysis, 2D natural images, and 3D scenes. 
We show that TNF reconstructs signals more accurately than grid-based and image encoders whose representations are the same size or up to an order of magnitude larger, when trained on the same data. This comes at the cost of test-time optimization of the tokens.
With a learned prior over the tokens, posterior sampling reaches a lower CRPS and posterior-mean error than Gaussian and neural processes when observations are sparse. TNF tokens further develop content-adaptive attention without supervision, support interpolation between signals, and support downstream generative modeling. Together these results position learned tokenization as a flexible primitive for representing and reasoning about continuous scientific signals.
\end{abstract}

\section{Introduction}
\label{sec:intro}

Learning compact and generalizable representations of continuous signals remains a central challenge in machine learning.
This capability is particularly important in various scientific domains, where a fundamental challenge is reconstructing underlying physical fields and quantifying their uncertainty from sparse, scattered measurements. Classical approaches to representation learning typically map data into latent spaces using modality-specific encoders. 
While modern foundation models have demonstrated the power of tokenized representations to capture structure and reason about it, adapting this approach to continuous signals has typically required handcrafted discretizations, such as image patches or voxel grids. 
These grid-based tokenizers face significant limitations in scientific applications, where they struggle to handle non-uniform or sparse observations because they rely on a fixed discretization grid.

Implicit Neural Representations (INRs), also called Neural Fields (NFs), offer an alternative by modeling signals as continuous functions, mapping coordinates to values. 
Examples include SIREN~\citep{DBLP:journals/corr/abs-2006-09661} for high-frequency image reconstruction, NeRF~\citep{mildenhall2020nerf} for 3D scene rendering, and applications to scientific imaging such as CryoDRGN~\citep{Zhong_2021} for heterogeneous cryo-EM and NeRP~\citep{DBLP:journals/tnn/ShenPX24} for sparse medical reconstruction. 
While most INRs are limited in scalability due to their per-instance training, some conditional variants such as Functa~\citep{DBLP:journals/corr/abs-2201-12204} improve efficiency by sharing a decoder across instances. However, these models often compress each signal into a \emph{global latent}, which can discard localized structure and harm performance~\citep{bauer2023spatial}.
This motivates our central question: can continuous signals be tokenized into compact, learnable sets of tokens that provide structured representations for reconstruction, generation, and probabilistic inference without relying on grid-based discretizations?

We propose \textbf{Tokenized Neural Fields (TNF)}, a unified framework that represents each signal through a small set of learnable tokens coupled with a shared coordinate-conditioned decoder.
Rather than relying on an imposed feed-forward encoder or predefined patch grids to extract features, TNF's tokens are directly optimized per instance.
This optimization-driven approach yields a structured tokenization where individual tokens naturally specialize to distinct aspects of the signal,  interacting with coordinate queries solely via cross-attention.
By abandoning rigid grid assumptions in favor of direct interaction with continuous coordinates, 
TNF naturally handles sparse data regimes where grid-based tokenizers typically fail. 
This approach yields scalable training, efficient adaptation and structured token spaces that support both high-quality reconstruction and probabilistic generative modeling.

To demonstrate the efficacy of TNF for complex signal representation, we validate our approach across a range of continuous domains: 
\begin{itemize}
    \item \textbf{1D functions}: We show that TNF's tokens can accurately recover smooth continuous functions with dynamic structure.
    \item \textbf{2D Physical Fields}: We demonstrate the capacity to reconstruct 2D Navier-Stokes fluid dynamics and simulated black hole imaging from sparse observations, outperforming grid-based tokenization with nearest-neighbor, linear or cubic interpolation as well as per-instance fits. 
    We also show that, with a learned prior over the tokens, TNF posterior samples outperform Gaussian and neural processes when observations are sparse.
    \item \textbf{Weather Fields}: We evaluate TNF on ERA5 weather reanalysis data, demonstrating accurate reconstruction of temperature, pressure, and wind fields from sparse observations while outperforming grid-based tokenization approaches down to 5\% observed points and, with a learned prior over the tokens, also Gaussian and neural processes at the sparsest densities. 
    \item \textbf{2D Natural Images}: We benchmark our method on natural images against encoder-based architectures retrained on the same data, reaching a higher PSNR with representations up to an order of magnitude smaller. We also demonstrate downstream generative modeling via diffusion transformers.
    \item \textbf{3D scenes}: We provide evidence for TNF's capacity to model complex, high-dimensional functions, where tokenized representations enable geometry-free, consistent novel view synthesis and 3D generative modeling.
\end{itemize}

Together, these results highlight TNF's tokenization as a powerful approach for bridging neural fields with the structured reasoning required for effective representation and inference in continuous domains, at the cost of test-time optimization.

\section{Related Work}
\label{sec:related_work}

Below we review the closest threads of prior work relevant to TNF's design and its scientific scope.

\paragraph{Probabilistic models of continuous signals.}
A classical tool for inferring continuous fields from scattered observations is the Gaussian Process (GP), which provides a calibrated posterior over function values but scales poorly with the number of observations. Neural-network counterparts of this idea aim to retain the probabilistic perspective while learning the underlying prior from data. Conditional Neural Processes (CNPs)~\citep{garnelo2018conditional} and Neural Processes (NPs)~\citep{garnelo2018neuralprocesses} learn distributions over functions conditioned on context observations, blending GP-style inference with deep learning. Attentive variants such as attentive-NP~\citep{kim2019attentiveneuralprocesses} and Transformer-NP~\citep{pmlr-v162-nguyen22b} use attention to better capture long-range dependencies between context and target points, improving generalization to data regimes typical in scientific applications, such as non-uniform sampling, partial observability, and varying observation density. These methods operate directly on $(x, y)$ pairs of coordinates and values and emphasize uncertainty in the predictions. Our approach is complementary: instead of producing a posterior over function values at queried locations, we produce \emph{structured, tokenized summaries} of an entire underlying field, which can subsequently be used for downstream tasks, transferred across instances, and support probabilistic reasoning at the level of the representation itself: in Section~\ref{sec:posterior} we combine the decoder with a learned prior over tokens and compare posterior sampling over tokens with a GP, an attentive and a transformer neural process on the same sparse observations.

\paragraph{Per-instance NF training.}
The simplest use of Neural Fields (NFs) is to fit one network per signal (e.g. an image, a weather snapshot, a single flow field or a single 3D scene). Architectures such as SIREN~\citep{DBLP:journals/corr/abs-2006-09661}, which uses sinusoidal activations to faithfully represent high-frequency content, and NeRF~\citep{mildenhall2020nerf}, which reconstructs volumetric scenes from images via differentiable rendering, achieve high reconstruction fidelity in this regime. 
A common limitation in this approach for scientific applications, is that each new observation is treated as an isolated optimization problem and structure is never amortized across the dataset, so regularities present in a collection of related physical fields are not exploited. Our framework instead shares a decoder across all instances and represents each one through a compact set of per-instance tokens, so that the shared component captures the geometry of the field family while the tokens specialize to each individual realization.

\paragraph{Learned initialization for NFs.}
A partial response to the cost of per-instance optimization is to meta-learn a good initialization that converges quickly on new signals. \cite{DBLP:journals/corr/abs-2012-02189} is a representative example, where the weights of each NF per scene are meta-learned using the MAML~\citep{finn2017modelagnosticmetalearningfastadaptation} approach. While this reduces wall-clock time per fit, the optimized weights themselves remain the representation of each signal, and the resulting weight vectors are high-dimensional and lack a structure that one can transport across datasets or use as input to further models. This motivates representations that are explicitly compact and structured by design, which is what we pursue here.

\paragraph{Conditional NFs and auto-decoding.}
A more powerful approach is to learn a shared decoder conditioned on per-instance latent vectors, so that the decoder captures common structure across the dataset and the latents act as compact representations. Functa~\citep{DBLP:journals/corr/abs-2201-12204} applies this idea to general continuous signals, and several works pursue it for 3D scene generation \citep{bautista2022gaudi,chen2023singlestagediffusionnerfunified,yang2023learningdiffusionpriornerfs,haider2025predicting}.
The underlying mechanism, jointly optimizing per-instance latents with a shared decoder, is known as \emph{auto-decoding}~\citep{bojanowskiOptimizingLatentSpace2019,park2019deepsdflearningcontinuoussigned}. In the scientific setting this is appealing because the decoder serves as a learned prior over fields and the latents act as a low-dimensional summary of each measurement or simulation. However, when the latent is a single global vector, it tends to compress out local structure, which is a real problem when the field of interest is spatially heterogeneous, as is typical in weather, fluid, or imaging data. Spatial-Functa~\citep{bauer2023spatial} addresses this by imposing a spatially-structured latent. Our work takes a further step: rather than fix the structure of the representation in advance, we let it emerge from optimization, so that tokens attend to distinct regions or modes of variation of the field without an a-priori spatial template.

\paragraph{Attention-based and token-based representations.}
A separate thread of work uses attention to make NFs more reusable across instances. TransINR~\citep{chen2022transformersmetalearnersimplicitneural} treats Transformers as meta-learners for INRs. IPC~\citep{kim2023generalizableimplicitneuralrepresentations} introduces compositional instance-pattern codes to encourage reusability of representations across signals. ANR~\citep{zhang2024attentionbeatslinearfast} uses attention within a heavy encoder-decoder hypernetwork to generate signal-specific tokens. In 3D, token-based scene representations have been explored by OSRT~\citep{sajjadi2022objectscenerepresentationtransformer}, 3DShape2VecSet~\citep{zhang20233dshape2vecset3dshaperepresentation}, and equivariant neural fields~\citep{wessels2025groundingcontinuousrepresentationsgeometry}, the latter directly leveraging geometric structure of the underlying domain. These methods establish that attention and tokenization are productive primitives for structured signal representation. They share, however, a reliance on handcrafted or heavy auxiliary encoder networks to produce tokens from raw inputs, a design that is most natural for image or 3D volume inputs and harder to port to the irregular, noisy, partially-observed measurement modalities ubiquitous in scientific applications. We instead obtain tokens directly via gradient-based optimization against the observed measurements, which removes the encoder design choice and applies uniformly across modalities, including sparse and scattered observation regimes that grid- or patch-based tokenizers cannot natively handle. Concretely, TNF differs from these methods in three respects. (1) In token construction, the tokens are an unordered set optimized per instance, not the output of an encoder (TransINR, IPC, ANR, OSRT, 3DShape2VecSet) nor a latent tied to a spatial grid (Spatial-Functa). (2) In feature interaction, the decoder reads the tokens only through cross-attention from the query coordinate, so a token's region is not fixed in advance but emerges, and is modulated by the content of each instance (Section~\ref{sec:experiments}). (3) In inference, the same decoder serves auto-decoding, meta-learned adaptation and, with a prior over tokens, posterior sampling, with no change of architecture.

\paragraph{Neural operators and scientific machine learning.}
A complementary line of work targets not the representation of a single field but the learning of \emph{maps between function spaces}, for example from an initial condition to a PDE solution. The Fourier Neural Operator~\citep{DBLP:conf/iclr/LiKALBSA21} and DeepONet~\citep{DBLP:journals/natmi/LuJPZK21} are two influential instances; the broader neural-operator framework is reviewed by~\citet{JMLR:v24:21-1524}. PDEBench~\citep{DBLP:conf/nips/TakamotoPLMAPN22} provides standardized benchmarks for this line of work, including Navier-Stokes settings; our Navier-Stokes experiments use downsampled vorticity snapshots of such a simulation as a sparse-observation benchmark, not as an operator-learning task. Neural operators amortize a \emph{forward solution map} across initial conditions or parameters, whereas TNF amortizes the \emph{representation} of individual fields across a dataset of observations. The two goals are complementary, and one could in principle compose them by using TNF tokens as the input or output of an operator that maps between scientific-field instances.

\paragraph{Foundation models for atmospheric science.}
Several recent works train large neural models on ERA5 reanalysis and related atmospheric science data for short- and medium-range forecasting. FourCastNet~\citep{DBLP:journals/corr/abs-2202-11214} uses adaptive Fourier neural operators for global forecasting at high spatial resolution. GraphCast~\citep{Lam_2023} uses a graph neural network on a hierarchical icosahedral mesh. AtmoRep~\citep{DBLP:journals/corr/abs-2308-13280} trains a stochastic Transformer on multi-variable atmospheric data. ClimaX~\citep{pmlr-v202-nguyen23a} 
adapts the Vision Transformer architecture to multi-variable weather and climate data and treats spatial patches as tokens. 
These approaches inherit grid-based tokenization (patches over the latitude-longitude grid); TNF instead learns tokens directly via gradient-based optimization, avoiding the fixed-grid assumption that becomes a limitation as observation density varies.

\paragraph{Scientific imaging reconstruction.}
Implicit neural representations have been applied to a range of scientific imaging tasks where the underlying signal is continuous and observations are noisy or sparse. CryoDRGN~\citep{Zhong_2021} represents heterogeneous protein conformations as a coordinate-conditioned neural field optimized against cryo-EM micrographs; NeRP~\citep{DBLP:journals/tnn/ShenPX24} applies INRs with prior embedding to sparsely sampled medical-image reconstruction. In radio interferometric imaging, regularized maximum-likelihood reconstruction methods such as CHIRP~\citep{Bouman_2016_CVPR} laid the algorithmic groundwork later used in the first Event Horizon Telescope reconstruction of the M87 supermassive black hole~\citep{EHT_M87_2019}, a setting that requires reconstruction from extremely sparse, scattered measurements. Our black-hole benchmark uses simulated images of this kind, downsampled and observed at sparse subsets of their pixels; reconstruction from the interferometric measurements themselves is outside the scope of this paper. These applications motivate frameworks like TNF that aim to make continuous-signal representations compact, reusable, and well-suited to data regimes where grid-based methods struggle.

\section{Tokenized Neural Fields (TNF)}
\label{sec:methodology}

We propose a unified framework for learning compact and flexible signal representations using a small set of learnable tokens and a shared coordinate-conditioned decoder. 
Each instance, whether a function, image, or any other continuous signal, is represented by a fixed set of latent tokens. These tokens are optimized to reconstruct the underlying signal via a shared decoder network, enabling instance-specific adaptation while maintaining global generalization. This formulation removes the need for modality-specific encoders or per-instance networks and supports scalable, transferable representations across domains.

\subsection{Overview}

\begin{figure}[t]
\centering
    \includegraphics[width=0.8\linewidth]{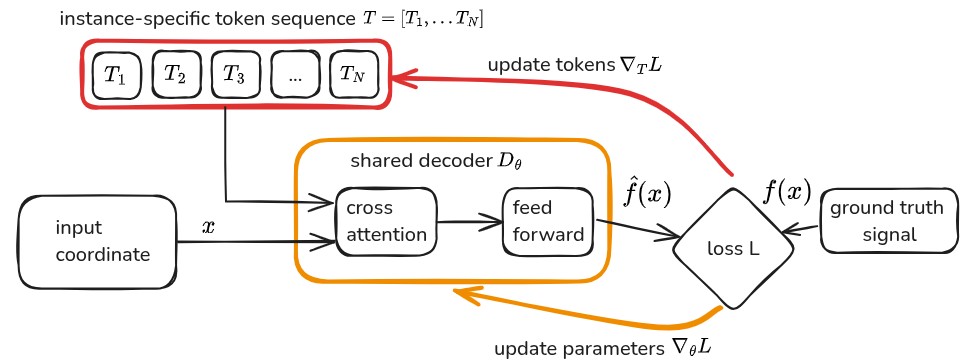}
  \caption{TNF: An instance-specific token sequence $T$ is queried by and input coordinate $x$ via a shared decoder $D_\theta$ using cross-attention and feed-forward layers. The prediction $\hat{f}(x)$ is compared to the ground truth $f(x)$ to compute a loss $L$, which is then used to update both the tokens and the shared decoder parameters. }
  \label{fig:tnf}
\end{figure}

Let \( f : \mathbb{R}^d \rightarrow \mathbb{R}^c \) denote a continuous signal (e.g., a 1D curve, a 2D image or a physical field). 
Rather than using an encoder on patches of points in $f$, or fitting a dedicated neural field for each \( f \), we associate it with a learnable token set:
\[
T = \{T_n\}_{n=1}^N, \quad T_n \in \mathbb{R}^{d_t}
\]
A shared decoder \( D_\theta \) maps coordinates and tokens to signal outputs:
\[
\hat{f}(x) = D_\theta(x, T)
\]
As illustrated in Figure~\ref{fig:tnf}, the decoder is trained across a dataset of signals, while the token sets are optimized per instance. 
During inference, the decoder remains fixed and only the tokens are adapted to new data.

\subsection{Coordinate-Conditioned Decoding}

TNF's decoder maps a coordinate \( x \in \mathbb{R}^{d_x} \) and the token set \( T \) to the signal prediction \( \hat{f}(x) \). 
Its design is flexible and can adapt to various data modalities. A natural choice when using token-based representation is to use cross-attention between the coordinate $x$ and the signal's token set $T$. 
Cross-attention enables dynamically extracting relevant content from the token set into different locations in the continuous signal.

The architecture of the decoder consists of passing the inputs (together with sequential positional encoding) through linear transformations followed by a sine activation function. Then, cross attention is performed between the coordinate and the tokens, followed by several linear layers coupled with sine activations, except for a sigmoid activation in the last layer. 
We follow the standard transformer and use layer normalization on the tokens before the cross attention, a residual connection between the query and the attention output and layer normalization after the residual connection. 
We use this approach throughout our experiments, where our decoders mainly differ in the number of layers, their dimensions and the dimensions of the input $x$ and output $\hat{f}(x)$. More details are specified in Appendix~\ref{app:implementation} and Figure~\ref{fig:decoder}.

\subsection{Training and Inference}

A core design principle of TNF is to separate instance-specific and instance-agnostic components: the token set $T^i$ is unique to each instance $i$, while the decoder $D_\theta$ is shared across all instances. 

Training is done end-to-end across a dataset of $M$ signals by minimizing a reconstruction loss:
\begin{equation}
\arg\min_{\theta, ~\{T^i\}_{i=1}^M} ~\frac{1}{M} \sum_{i=1}^M \frac{1}{K} \sum_{j=1}^K  \left\| {f_i}(x_j) - D_\theta(x_j, T^i) \right\|^2	
\end{equation}
where \( \{x_j\}_{j=1}^K \) are randomly sampled coordinates.

We consider two main approaches for training:

\paragraph{Standard Auto-Decoding:} Following this  approach~\citep{bojanowskiOptimizingLatentSpace2019,park2019deepsdflearningcontinuoussigned}, each signal instance \( f_i \), is coupled with a persistent token set $T^i = \{ T_n^i\}_{n=1}^N$ which is jointly optimized with the shared decoder $D_\theta$, both
using the same reconstruction loss (illustrated in Figure~\ref{fig:tnf}).
Training is performed by stochastic gradient descent, where each iteration updates the shared decoder parameters and the token set corresponding to the signals used in the batch.  
At inference time, the decoder is kept fixed and new tokens are adapted to unseen data by gradient-based optimization of the tokens alone (details per domain in Appendix~\ref{app:exp_details}). 

\paragraph{Meta-Learning for Accelerated Inference:} To improve the efficiency of token adaptation at inference time, we optionally employ a meta-learning optimization strategy based on MAML~\citep{finn2017modelagnosticmetalearningfastadaptation} (as used also in Functa~\citep{DBLP:journals/corr/abs-2201-12204}) in some of our experiments.
This approach incorporates the gradient-based adaptation process as part of the forward pass during training. For each sample in a batch, the token set undergoes an inner loop of a few gradient descent steps (typically three) to reconstruct the signal. 
The shared decoder is then updated in the outer loop by backpropagating through these unrolled inner optimization steps. 
This encourages the decoder to learn a parameters space where novel signals can be accurately tokenized with only a minimal number of gradient updates, drastically accelerating the adaptation process for downstream tasks.

\section{Experiments}
\label{sec:experiments}

We evaluate Tokenized Neural Fields (TNF) across 1D function regression, 2D physical field reconstruction, weather data modeling, 2D natural images, and 3D scenes. Across these domains, our goal is to demonstrate the generality, compactness, and flexibility of learning per-instance tokens paired with a shared decoder.

Beyond standard dense reconstruction, we introduce a variable-density evaluation for our scientific datasets to highlight a key advantage of TNF: the ability to handle non-uniform, sparse observations without relying on fixed discretization grids. We compare TNF against a grid-based baseline where both models reconstruct the full signal from randomly subsampled points. While the baseline requires interpolating these sparse points onto a regular grid (with nearest-neighbor, linear or cubic interpolation), TNF directly optimizes its tokens on the scattered coordinates. We also compare with a SIREN fitted from scratch to the observations of each instance, and, in Section~\ref{sec:posterior}, with Gaussian processes and neural processes, which infer a posterior over the field from the same observations.

Finally, we turn to two natural-signal domains, 2D images and 3D scenes. Because these are signals we perceive directly, they let us inspect qualitatively what the tokens learn: we show that TNF tokens develop content-adaptive attention and support downstream generative modeling. Natural images are also a domain with a large body of dedicated work on tokenized representation learning, which makes them a natural testbed for comparing our domain-agnostic approach against state-of-the-art encoder-based models.

\subsection{1D Functions}

\begin{figure}[t]

\centering
  \begin{tikzpicture}
    \node[anchor=south west, inner sep=0] (img) at (0,0) {\includegraphics[width=0.97\linewidth]{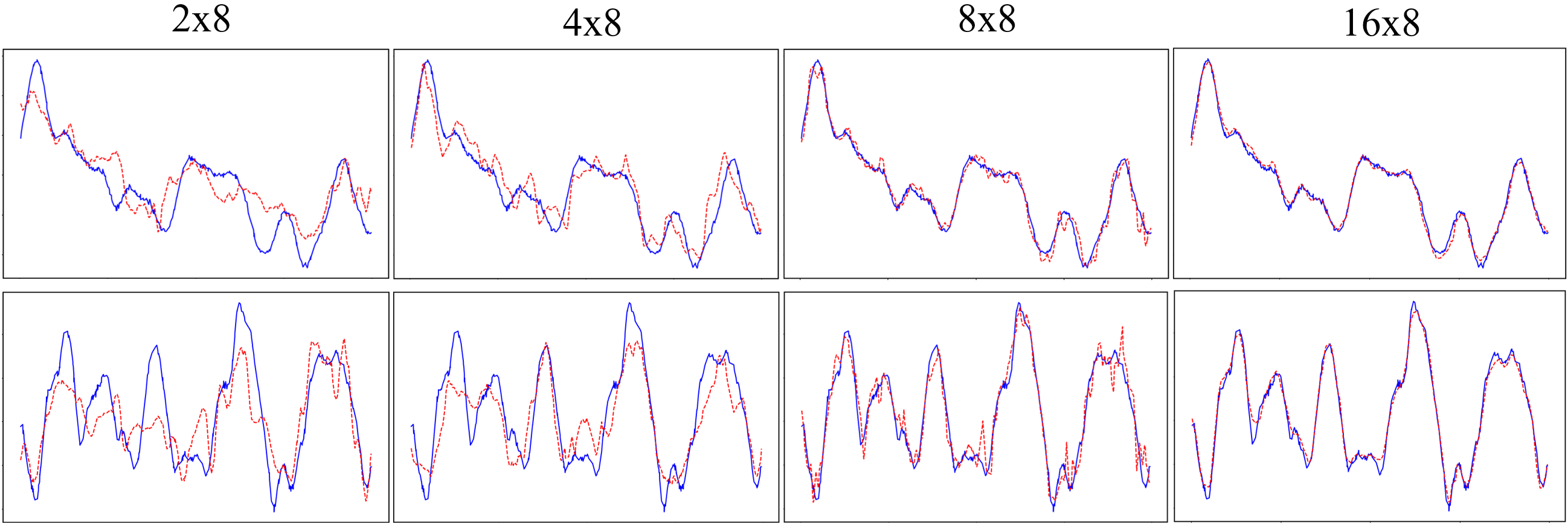}};
    \begin{scope}[x={(img.south east)}, y={(img.north west)}]
      \node[rotate=90, anchor=south, font=\small] at (0,0.70) {RBF};
      \node[rotate=90, anchor=south, font=\small] at (0,0.25) {Matérn};
      \node[anchor=north east, fill=white, inner sep=1pt, font=\scriptsize] at (0.2437,0.8956) {$0.113 \pm 0.026$};
      \node[anchor=north east, fill=white, inner sep=1pt, font=\scriptsize] at (0.4921,0.8956) {$0.061 \pm 0.021$};
      \node[anchor=north east, fill=white, inner sep=1pt, font=\scriptsize] at (0.7406,0.8956) {$0.035 \pm 0.019$};
      \node[anchor=north east, fill=white, inner sep=1pt, font=\scriptsize] at (0.9917,0.8956) {$0.018 \pm 0.011$};
      \node[anchor=north west, fill=white, inner sep=1pt, font=\scriptsize] at (0.0059,0.4337) {$0.111 \pm 0.021$};
      \node[anchor=north west, fill=white, inner sep=1pt, font=\scriptsize] at (0.2552,0.4337) {$0.057 \pm 0.023$};
      \node[anchor=north west, fill=white, inner sep=1pt, font=\scriptsize] at (0.5036,0.4337) {$0.030 \pm 0.019$};
      \node[anchor=north west, fill=white, inner sep=1pt, font=\scriptsize] at (0.7521,0.4337) {$0.016 \pm 0.008$};
    \end{scope}
  \end{tikzpicture}
  \caption{1D function reconstruction using TNF. Ground truth functions (blue) are sampled from Gaussian Processes with RBF kernel (top row) and Matérn kernel (bottom row). TNF reconstructions are shown in red. Columns correspond to representation with increasing token counts (\(2 \times 8\), \(4 \times 8\), \(8 \times 8\), and \(16 \times 8\)), demonstrating improved fidelity with more tokens. The number in each panel is the test MSE over 200 unseen functions, mean $\pm$ std over three training seeds.}
  \label{fig:recon1d}
\end{figure}

\begin{figure}[t]
\centering
    \includegraphics[width=\linewidth]{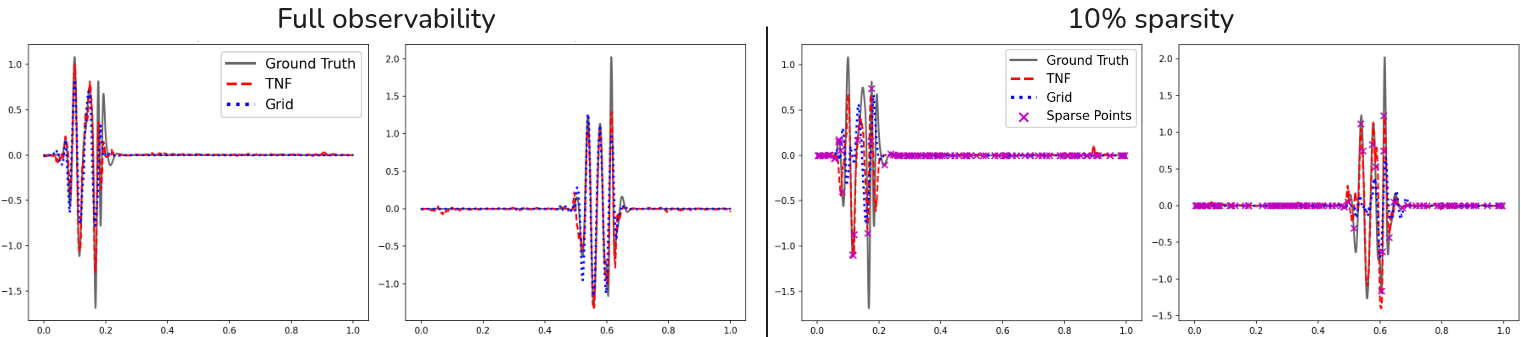}
  \caption{1D wave function reconstruction under variable density. Left: Reconstruction with $100\%$ observability. Right: Reconstruction from $10\%$ sparse observations (scattered points). TNF avoids the smoothing artifacts inherent to the grid baseline's interpolation step, accurately recovering the localized, high-frequency structures of the target signal even in the sparse regime.}
  \label{fig:1dwave}
\end{figure}

\begin{figure}[t]

\centering
    \includegraphics[width=\linewidth]{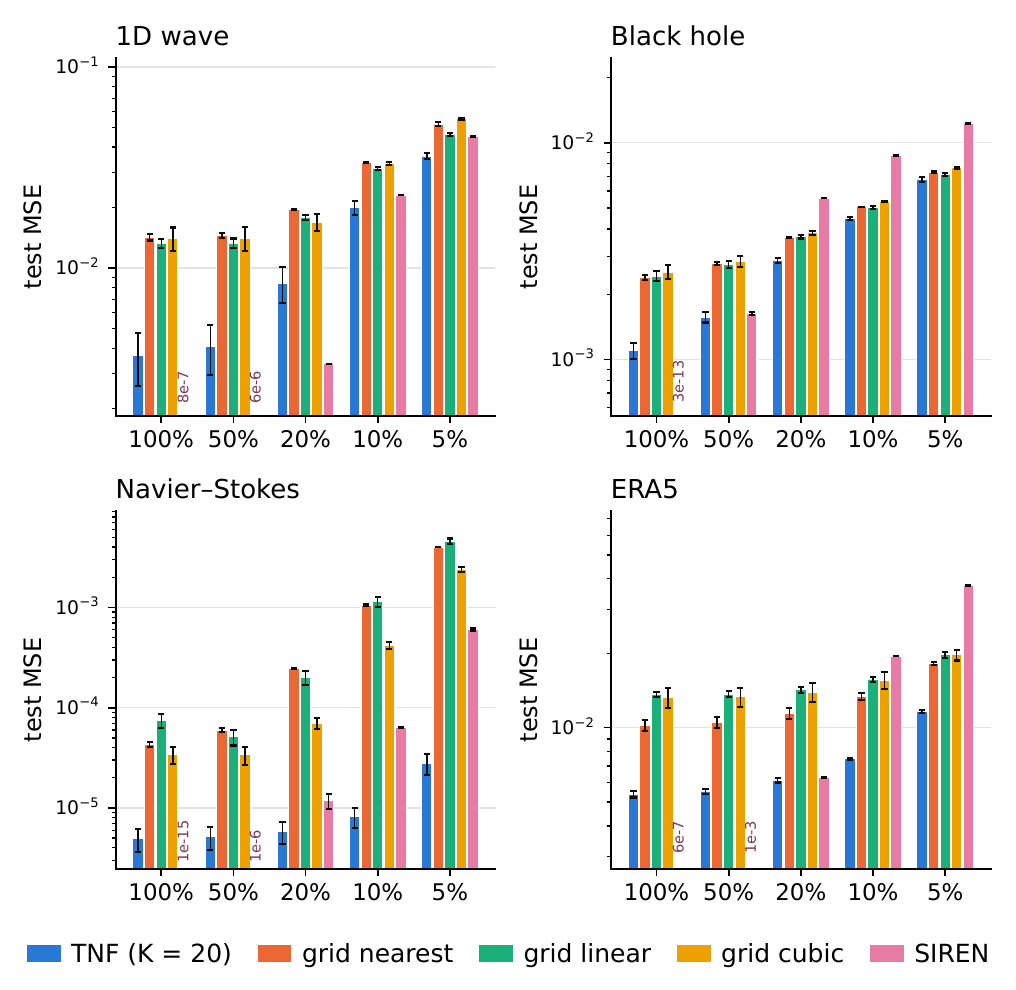}
  \caption{Reconstruction error (test MSE on the full grid, log scale) against the fraction of observed points on the 1D wave, black hole, Navier-Stokes and ERA5 datasets: 1000 test instances per dataset with fixed observation masks shared by all methods, mean and standard deviation over three training seeds. TNF adapts its tokens to the observations with $K = 20$ gradient steps from the meta-learned initialization. The grid baseline uses the same decoder and representation size, fed by a patch encoder of the input grid filled by nearest-neighbor, linear or cubic interpolation. SIREN is a network fitted from scratch to the observations of each instance with three fitting seeds (where it is far below the other methods we only mark the values). At 100\% all points are observed, so the error there measures the fit to the observations and not prediction at unobserved points. Densities below 5\%, where the observations leave the field increasingly ambiguous, are evaluated as posterior inference in Section~\ref{sec:posterior}. Per-density values are listed in Appendix~\ref{app:sparse}.}
  \label{fig:sparse_barplots}
\end{figure}

We sample 1K one-dimensional functions from Gaussian processes using RBF and Matérn kernels. Each function is represented by a compact set of learnable tokens optimized jointly with a shared coordinate-conditioned network. Detailed architectural and optimization settings are provided in Appendix~\ref{app:exp_details}.

As illustrated in Figure~\ref{fig:recon1d}, increasing the token capacity (\(2 \times 8\), \(4 \times 8\), \(8 \times 8\), and \(16 \times 8\)) consistently improves reconstruction fidelity, demonstrating that TNF provides a controllable tradeoff between compactness and representation accuracy for continuous 1D signals.

Next, we evaluate TNF under variable-density sparse observation conditions, comparing its performance against a grid-based baseline. The target signals are compositions of sinusoidal functions modulated by Gaussian envelopes with random amplitudes, frequencies, and centers, producing localized high-frequency structure over 1000 uniformly spaced points.

Both TNF and the grid baseline use matched token capacities and decoder architecture, while differing in how sparse observations are processed. TNF directly optimizes its tokens on scattered observations, whereas the grid baseline first interpolates the sparse subset onto a regular grid before encoding. TNF is trained by meta-learning with 3 inner-loop adaptation steps (5 on Navier-Stokes), and at test time the tokens are adapted with $K = 20$ steps. The accuracy for other values of $K$ and their cost, and additional implementation details, are provided in Appendix~\ref{app:exp_details}.

During training, each batch receives a random subset of observed points sampled uniformly from \(n_{\mathrm{sub}} \in [50,1000]\). Both methods are then evaluated on reconstruction of the full underlying signal.

Figure~\ref{fig:1dwave} presents qualitative comparisons under full and sparse observability, while Figure~\ref{fig:sparse_barplots} reports the reconstruction error across observation densities, from 100\% to 5\% of the 1000 points. TNF has a lower error than the grid baseline with any of the three interpolants at every density, by $3.6\times$ at full observation and $1.3\times$ at 5\%. The per-instance SIREN, which has no prior over the signal family, is the most accurate method when observations are dense (100\% to 20\%) and falls behind TNF at 10\% and 5\%.

\subsection{2D Physical Fields}
We next evaluate TNF on two-dimensional physical fields from computational physics simulations: simulated black hole accretion disk images and Navier-Stokes fluid dynamics snapshots. These are downsampled scientific fields observed at random subsets of their grid points, a controlled stand-in for scientific settings where observations are sparse and scattered. For both experiments, TNF is trained with meta-learning and used with $K=20$ steps. Detailed architectural and optimization settings are provided in Appendix~\ref{app:exp_details}.

\subsubsection{Black Hole Imaging}
The dataset consists of 30K simulated images of black hole accretion disks~\citep{karras_blackhole_dnn_github}, resized to \(28 \times 28\) single-channel images. Each image is represented as a continuous signal \(f:[-1,1]^2 \rightarrow \mathbb{R}\), where coordinates are generated from a regular meshgrid.

We compare TNF against a grid-based baseline with matched token capacity. For sparse reconstruction, TNF directly optimizes its tokens on scattered observations, while the grid baseline first maps the sparse observations onto the regular image grid using various interpolation methods.

\begin{figure}[t]
\centering
    \includegraphics[width=1\linewidth]{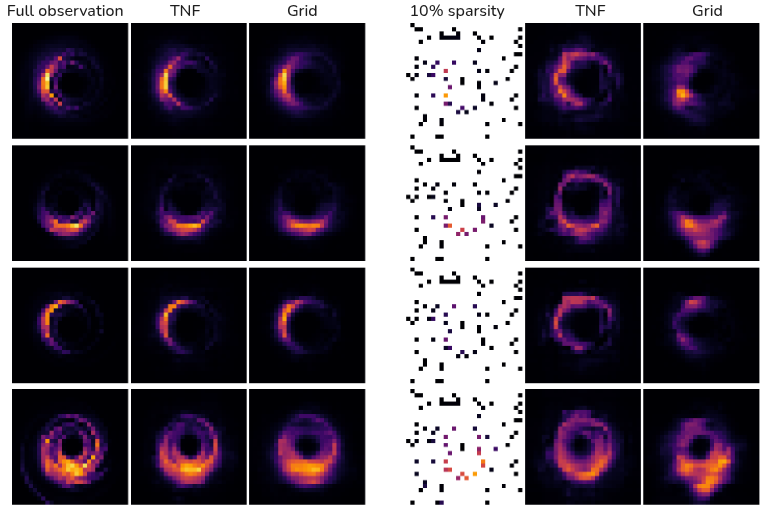}
  \caption{Black hole reconstructions from 28×28 simulated images using 16 tokens at different observation densities. Comparison of TNF against a grid-based baseline under full observation and 10\% sparse observation (78 pixels). %At 10\% density, TNF preserves the characteristic ring structure of the accretion disk, while the grid baseline produces diffuse, poorly localized reconstructions.%Predicting Black Hole imaging from tokens with different levels of observations.
  }
  \label{fig:blackhole}
\end{figure}

Results are presented in Figure~\ref{fig:sparse_barplots}. TNF has the lowest error of all methods from 50\% down to 5\% observed points, $2.2\times$ below the best grid interpolant at full observation and $1.1\times$ at 5\% (39 observed pixels); only the per-instance SIREN is more accurate at full observation. Figure~\ref{fig:blackhole} shows qualitative comparisons for full and \(10\%\) observation densities. At full observability, TNF recovers more details than the grid-based baseline. At \(10\%\) density (78 observed pixels), TNF better maintains the characteristic ring structure of the accretion disk.

\subsubsection{Navier-Stokes Fluid Dynamics}
The dataset consists of 60K vorticity snapshots (50K training, 10K test) from Navier-Stokes simulations~\citep{shi2025meshinformed}, resized to \(28 \times 28\) single-channel images. We use the same experimental setup as in the black hole experiment.% and also look at more extreme sparsity levels, down to \(1\%\) observation density (8 observed points), in order to probe the limits of reconstruction from minimal observations.

Figure~\ref{fig:sparse_barplots} presents the quantitative comparisons with different observation densities. TNF achieves substantially lower reconstruction error than the grid baseline at every density: at full observation its error is \(4.9 \times 10^{-6}\) against \(3.4 \times 10^{-5}\) for the best grid interpolant, and at \(5\%\) density (39 observed points) \(2.8 \times 10^{-5}\) against \(2.4 \times 10^{-3}\), a factor of 86. 

\begin{figure}[t]
\centering
    \includegraphics[width=1\linewidth]{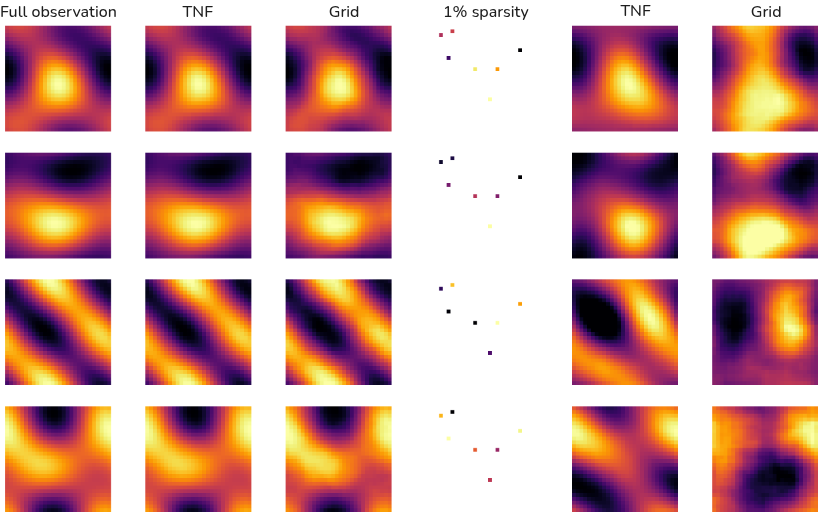}
  \caption{Navier-Stokes vorticity reconstructions using 16 tokens at different observation densities. TNF and a grid-based baseline reconstruct 28×28 vorticity snapshots from full and 1\% sparse observations. 
  }
  \label{fig:ns}
\end{figure}

Figure~\ref{fig:ns} shows the qualitative results for full observations and 1\% density.
At this extreme sparsity level, the grid baseline must reconstruct the full \(28 \times 28\) field by interpolation from only a few observations, resulting in blocky artifacts. In contrast, TNF leverages its learned continuous prior through token optimization, producing smooth and physically plausible reconstructions even from highly sparse measurements.

\subsection{ERA5 Weather Reanalysis}
To evaluate TNF on real-world scientific data, we use the ERA5 reanalysis dataset~\citep{hersbach2020era5} produced by the European Centre for Medium-Range Weather Forecasts (ECMWF). 
The dataset consists of 69,312 hourly snapshots (34,560 for training) on a \(41 \times 41\) latitude-longitude grid, of which the 1,245 points inside the inscribed circle are used, with four meteorological variables corresponding to surface pressure, 2-meter temperature, and the eastward and northward components of 10-meter wind velocity.

Coordinates are centered and scaled, and outputs are normalized separately for scalar quantities (pressure and temperature) and vector wind components. Wind vectors are normalized by the mean wind speed in order to preserve rotational structure.

We use the same sparse reconstruction framework as in the previous scientific experiments, employing meta-learning with 3 inner-loop adaptation steps and $K = 20$ test-time steps. TNF directly optimizes its token representations on sparse scattered observations, while the grid baseline first interpolates sparse measurements onto a regular grid before encoding. Detailed architectural and optimization settings are provided in Appendix~\ref{app:exp_details}.

Figure~\ref{fig:sparse_barplots} presents the quantitative results. TNF consistently outperforms the grid baseline, with an error lower by $1.9\times$ at full observation and $1.6\times$ at \(5\%\) (62 observed points) than the best of the three interpolants, and lower than the per-instance SIREN from 20\% downward.

\begin{figure}[htbp]
    \centering
    
    \begin{tabularx}{0.48\textwidth}{>{\centering\arraybackslash}X >{\centering\arraybackslash}X >{\centering\arraybackslash}X}
        \multicolumn{3}{c}{\small \textbf{Full Observation}} \\
        \small Observed & \small TNF & \small Grid
    \end{tabularx}
    \hfill
    \begin{tabularx}{0.48\textwidth}{>{\centering\arraybackslash}X >{\centering\arraybackslash}X >{\centering\arraybackslash}X}
        \multicolumn{3}{c}{\small \textbf{2\% Sparsity}} \\
        \small Observed & \small TNF & \small Grid
    \end{tabularx}

    \vspace{0.1cm}

    \includegraphics[width=0.48\textwidth]{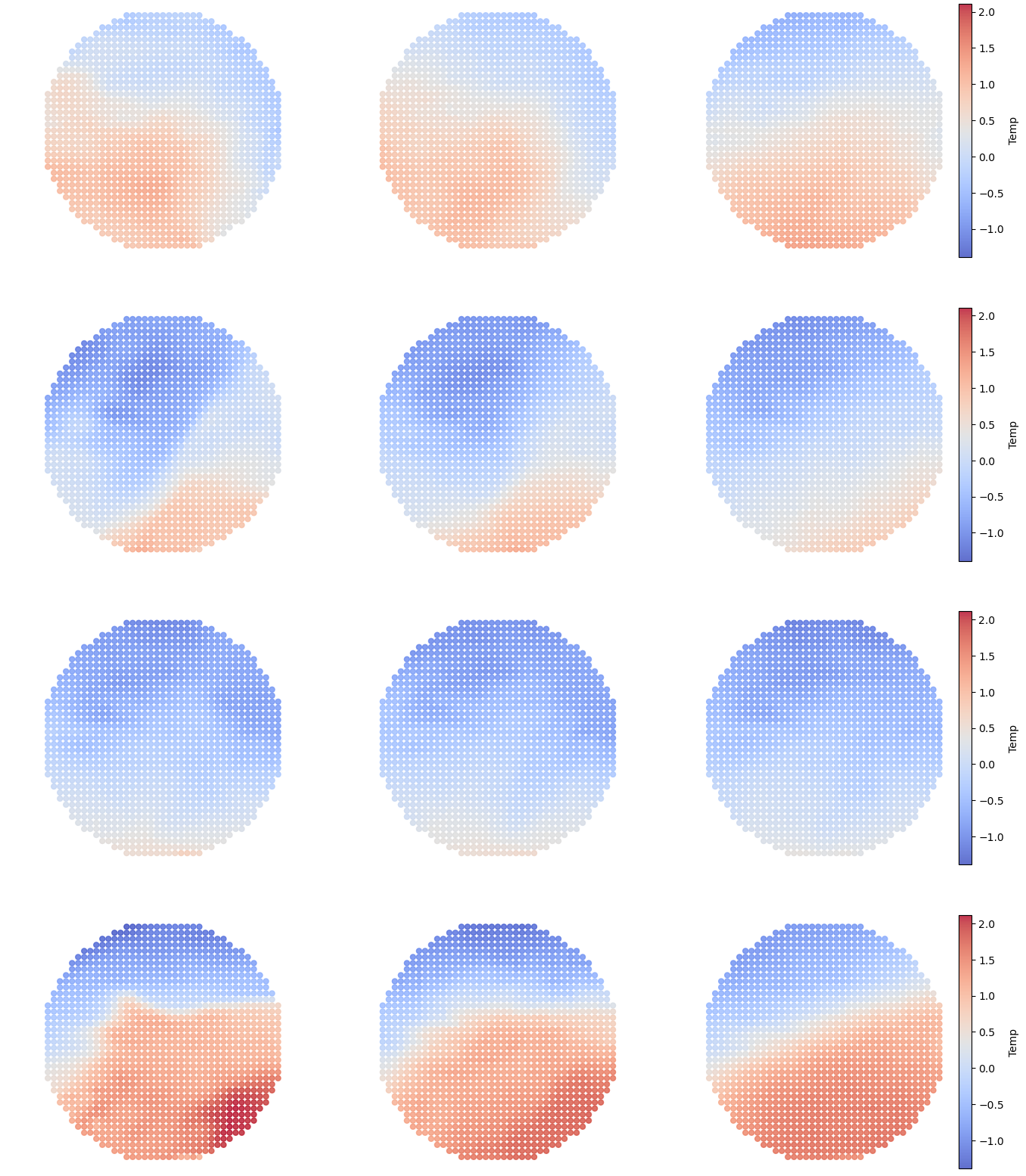}
    \hfill 
    \hspace{0.02\textwidth}
    \includegraphics[width=0.48\textwidth]{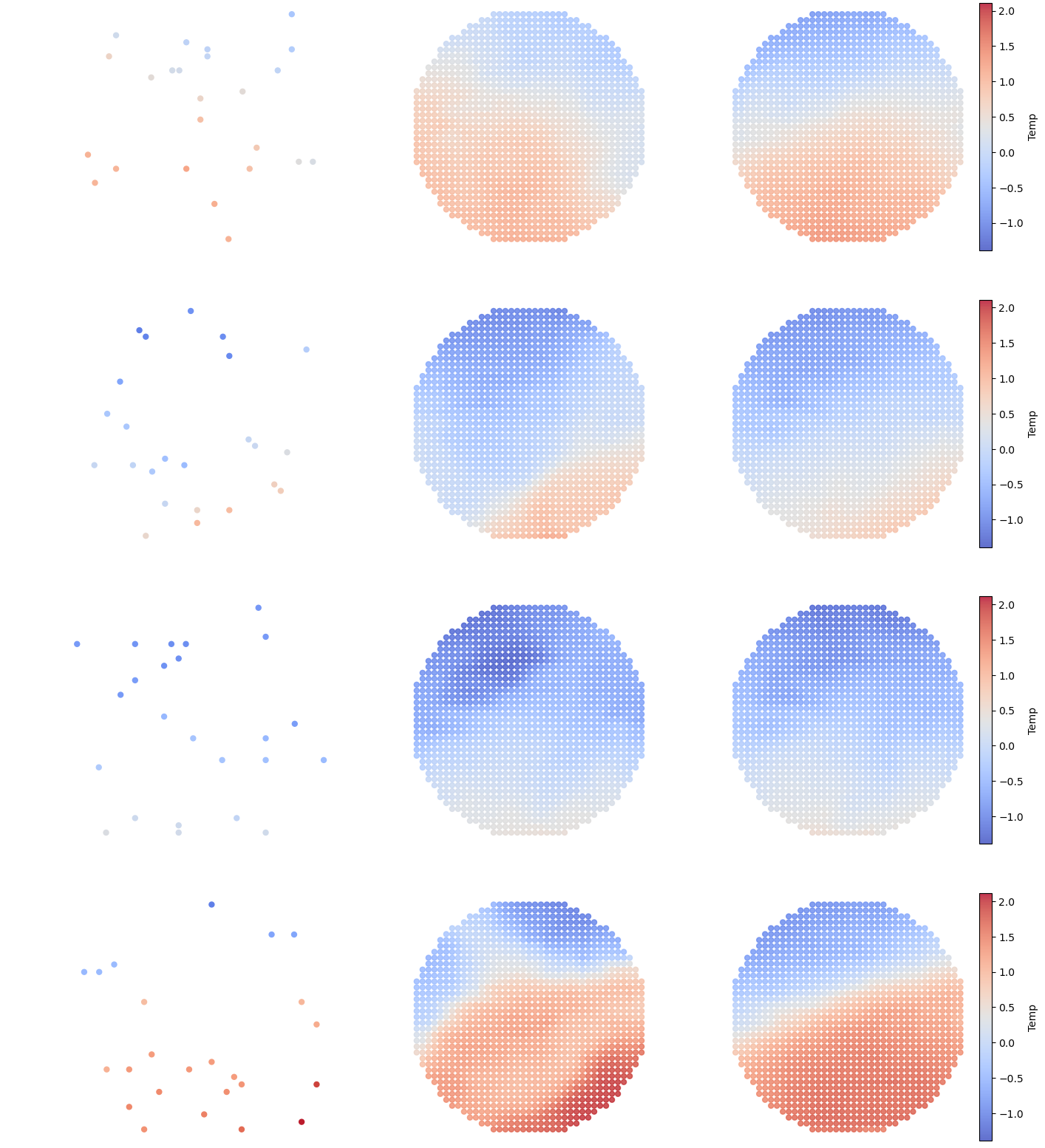}

    \vspace{0.5cm} % Gap between Temp and Wind rows

    \includegraphics[width=0.46\textwidth]{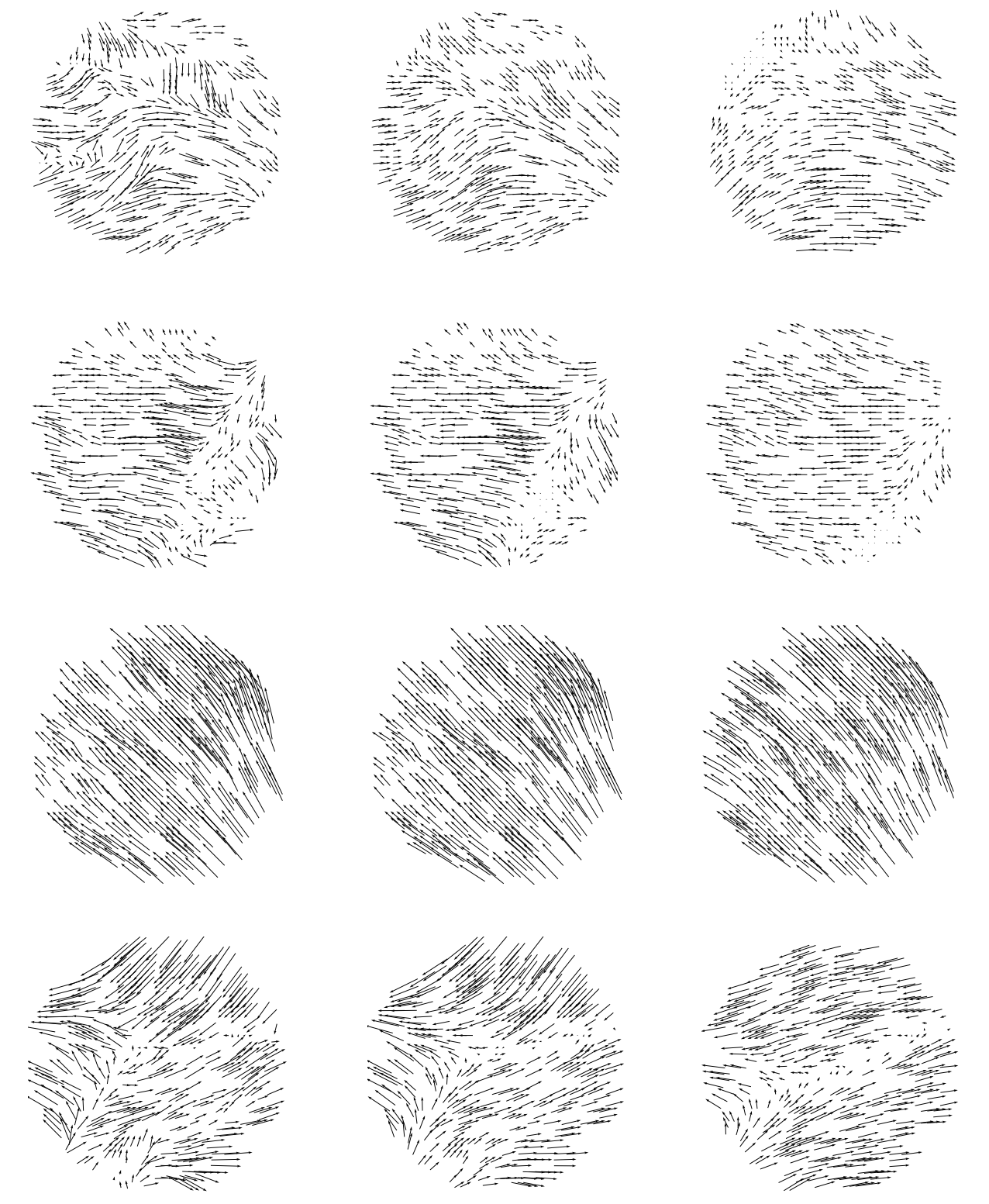}
    \hfill 
    \hspace{-0.9\textwidth}
    \includegraphics[width=0.46\textwidth]{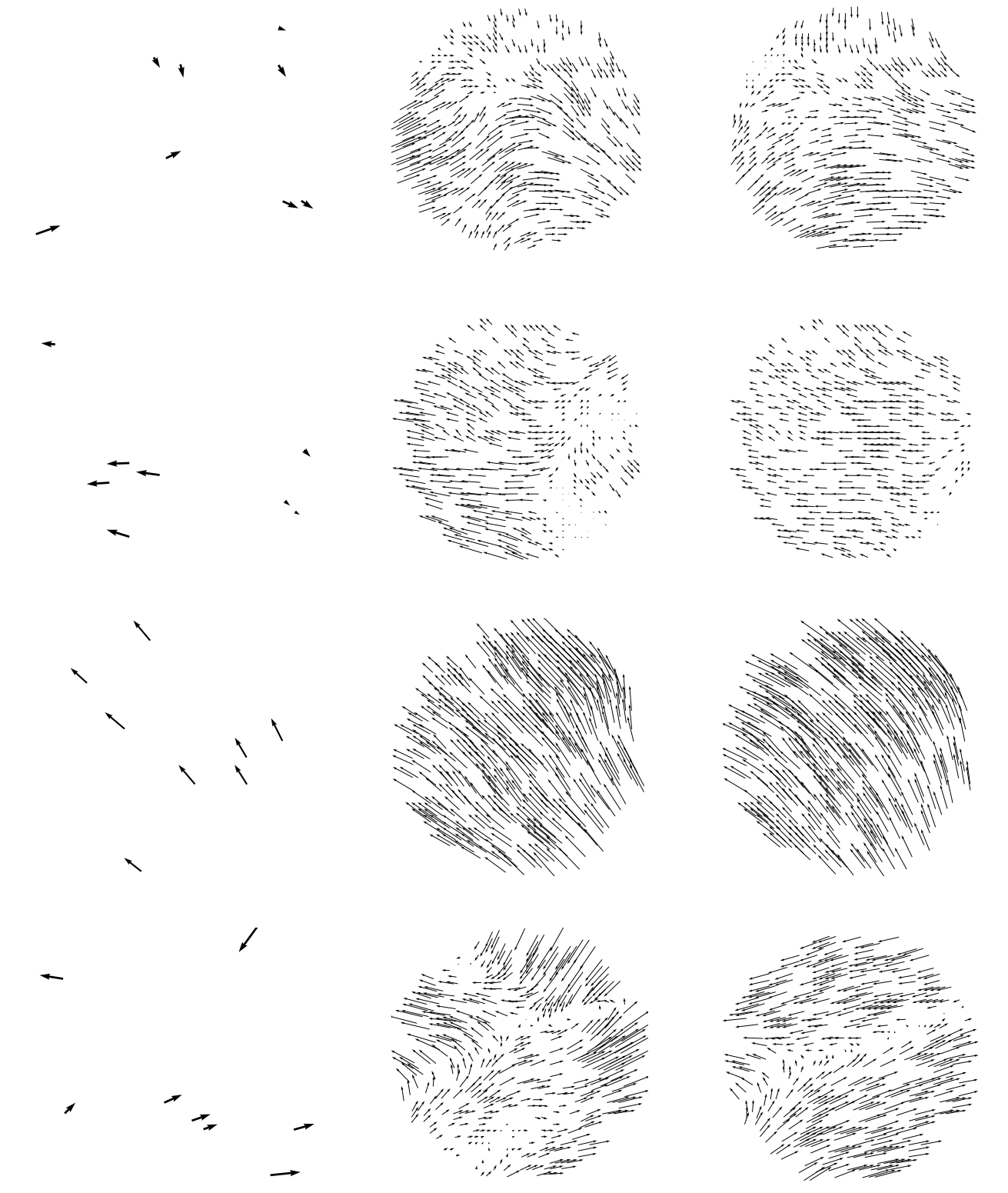}

    \caption{ERA5 temperature (top) and wind (bottom) reconstructions on a 41×41 latitude-longitude grid using 20 tokens. Each row represents a different sample, showing the observed input, the TNF reconstruction, and the grid-baseline reconstruction under full observation (left block) and 2\% sparse observation (right block). 
    At full density TNF reproduces fine spatial gradients and flow structure while the grid baseline shows visible smoothing; at 2\% density both methods recover large-scale patterns and fine-scale details become ambiguous.}
    \label{fig:era5}
\end{figure}

Figure~\ref{fig:era5} shows qualitative reconstructions of temperature and wind fields. At full observation density, TNF accurately reproduces fine spatial gradients and flow structure, while the grid baseline exhibits visible smoothing artifacts. At \(2\%\) density, both methods recover the large-scale spatial patterns, though fine-scale details become increasingly ambiguous.


\subsection{Posterior Sampling over Tokens}
\label{sec:posterior}

\begin{figure}[t]

\centering
    \includegraphics[width=0.86\linewidth]{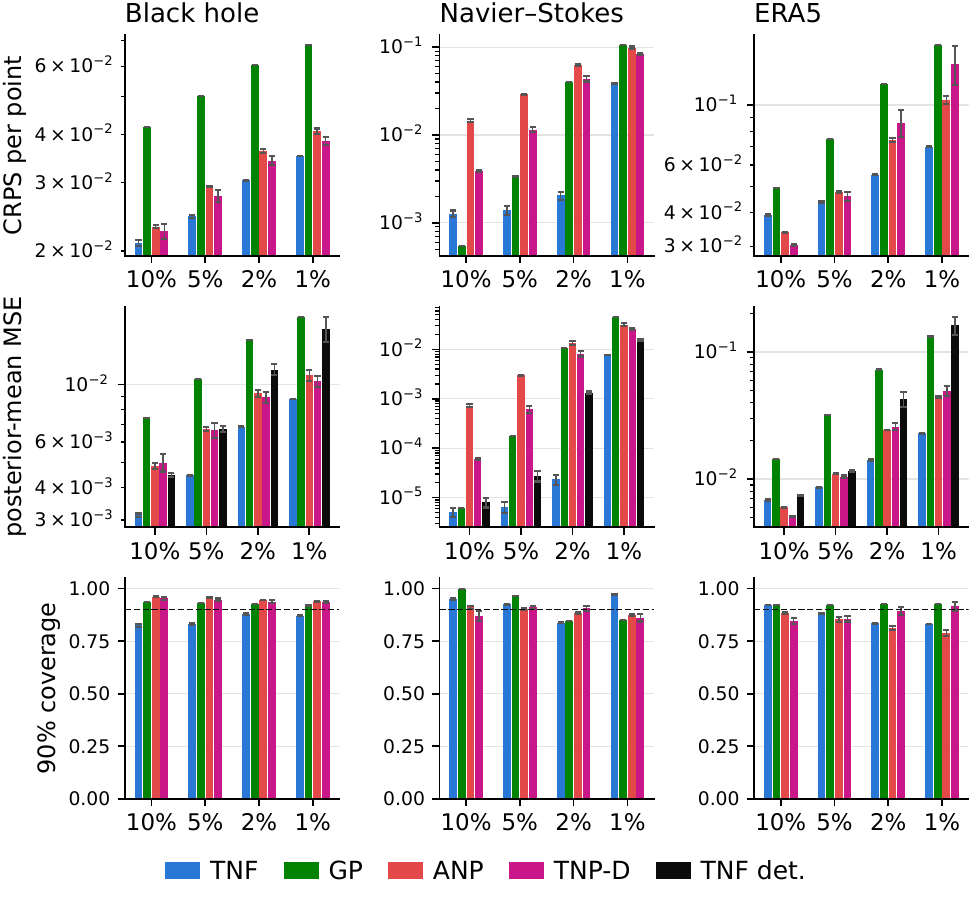}
  \caption{Posterior sampling over tokens at 10, 5, 2 and 1\% uniformly observed points on black hole, Navier-Stokes and ERA5 (1000 test instances per dataset, where error bars are standard deviation over three seeds). Rows: CRPS per point, MSE of the posterior mean (with the deterministic TNF reconstruction of Figure~\ref{fig:sparse_barplots} for reference) and the coverage of the central 90\% interval (dashed: the target 0.9). TNF: flow-matching prior over the tokens used with guided sampling. GP: the shared-hyperparameter kernel with the lowest validation CRPS (black hole and ERA5: Mat\'ern 3/2; Navier-Stokes: RBF); ANP and TNP-D: trained on the same data with context sizes covering all evaluated densities.}
  \label{fig:posterior}
\end{figure}

At the sparsest densities the observations do not determine the field, and a single reconstruction hides this ambiguity. Treating the tokens of an instance as a latent variable turns reconstruction into posterior inference: we fit a flow-matching prior $p(t)$ to the tokens of the training signals of each scientific dataset (black hole, Navier-Stokes and ERA5) and sample the posterior $p(t \mid y_{\mathrm{obs}}) \propto p(t)\,\mathcal{N}(y_{\mathrm{obs}};\, D(t, x_{\mathrm{obs}}), \sigma^2 I)$ through the frozen decoder $D$ with a guided sampler: the flow is integrated from noise to tokens, and each step is steered toward the observations by the gradient of the likelihood through the decoder. We draw 32 samples per instance, and the predictive distribution adds a per-point decoder-noise term fitted on validation instances. The sampler takes 0.2 to 17\,s per instance on one GPU. Details of the prior, the sampler, and its calibration are given in Appendix~\ref{app:posterior}. We compare with three methods that infer a posterior over the field from the same observations: a Gaussian process with the best shared-hyperparameter kernel per dataset, an attentive neural process (ANP) and a transformer neural process (TNP-D), both trained on the same data with context sizes covering all evaluated densities. Figure~\ref{fig:posterior} reports, at 10\% to 1\% observed points on the same 1000 test instances as above, the continuous ranked probability score (CRPS) per point, the MSE of the posterior mean (where we also compare to the deterministic TNF reconstruction), and the coverage of the central 90\% predictive interval.

\begin{figure}[t]

\centering
    \includegraphics[width=\linewidth]{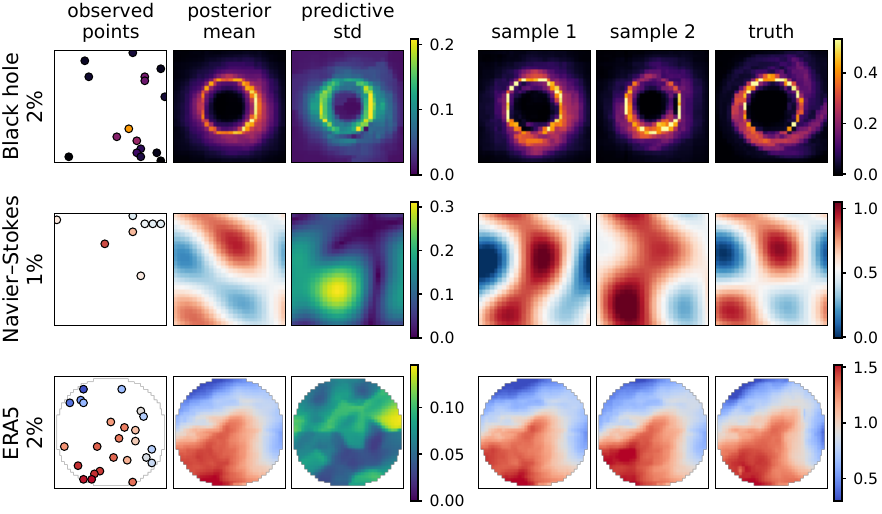}
    \caption{Posterior samples for one test instance per dataset with very few observations: 16 observed points on black hole (2\%), 8 on Navier-Stokes (1\%) and 25 on ERA5 (2\%, one of its four variables shown). Columns: the observed points, the posterior mean, the predictive standard deviation, two posterior samples and the truth. Instances are chosen by a fixed rule among the first 64 test instances: for black hole and ERA5 the one with the median posterior-mean error, and for Navier-Stokes the one with the largest predictive standard deviation, to show the posterior's spread when the observations leave the field undetermined. The two samples shown are the first two of the 32.}
  \label{fig:posterior_samples}
\end{figure}

TNF has the lowest CRPS in 10 of the 12 dataset-density combinations and the lowest posterior-mean MSE in 11 of 12. Its calibration is weaker: its 90\% intervals cover 0.83-0.97 of the true values, under-covering on black hole at 10\% and 5\% (0.83) and on ERA5 at 2\% and 1\% (0.84 and 0.83), where the GP stays at 0.92-0.94 (Table~\ref{tab:prob_cov}). Its advantage grows as the observations become sparser: the ratio of the best baseline's CRPS to TNF's rises from 0.78 at 10\% to 1.49 at 1\% on ERA5, is 1.07-1.13 at every density on black hole, and on Navier-Stokes it peaks at 20 at 2\%. At 10\%, where the observations constrain the field well, TNP-D has a lower CRPS on ERA5, and the GP on Navier-Stokes. On Navier-Stokes the errors of all methods rise between 2\% and 1\%, and that of TNF most sharply: down to 2\% it recovers these smooth fields almost exactly, whereas with only 8 observed points the posterior samples differ visibly (Figure~\ref{fig:posterior_samples}). The posterior mean is also a better point estimate than the deterministic reconstruction, by up to $56\times$ at 2\% observed points on Navier-Stokes, since the learned prior over tokens fills in what the observations leave open.

Figure~\ref{fig:posterior_samples} shows the posterior for single instances with 8 to 25 observed points. The samples agree with the observations and differ from each other away from them, where the predictive standard deviation is 1.2-24$\times$ larger than at the observed points, and on each instance the posterior mean has a lower error than the deterministic reconstruction ($2.0$-$14\times$).

\subsection{2D Image Modeling}

We evaluate TNF on 2D image reconstruction using the CelebA~\citep{liu2015faceattributes} and ImageNette~\citep{howard2018imagenette} datasets, and compare against recent encoder-based approaches including TransINR, IPC, and ANR, as well as the MAML-based neural field approach of~\citep{DBLP:journals/corr/abs-2012-02189} (Learned Init), all trained on our training images. In contrast to these methods, TNF directly optimizes compact per-instance token representations while sharing a single coordinate-conditioned network across all images.

For CelebA and ImageNette, we train on 10K and 9.5K images of resolution \(178 \times 178\) using the standard auto-decoding setup and evaluate on 100 held-out test images. At test time the tokens of an image are optimized by gradient descent for up to 10\,000 steps, with the step size and its decay selected on 100 validation images for each step budget. Detailed architectural and optimization settings are provided in Appendix~\ref{app:exp_details}. Since the baselines are retrained on these images, their PSNR is below the published values obtained with the full CelebA training split of 162K images (35.9, 33.3 and 30.4\,dB for IPC, TransINR and Learned Init in~\citet{kim2023generalizableimplicitneuralrepresentations}, against 30.6, 29.3 and 27.9\,dB here). Feed-forward encoders may lose more from a smaller training set than a method that optimizes each representation directly, so the comparison holds for models trained on the same images.

\begin{figure}[t]

\centering
\begin{minipage}[c]{0.52\linewidth}
    \centering
    \includegraphics[width=\linewidth]{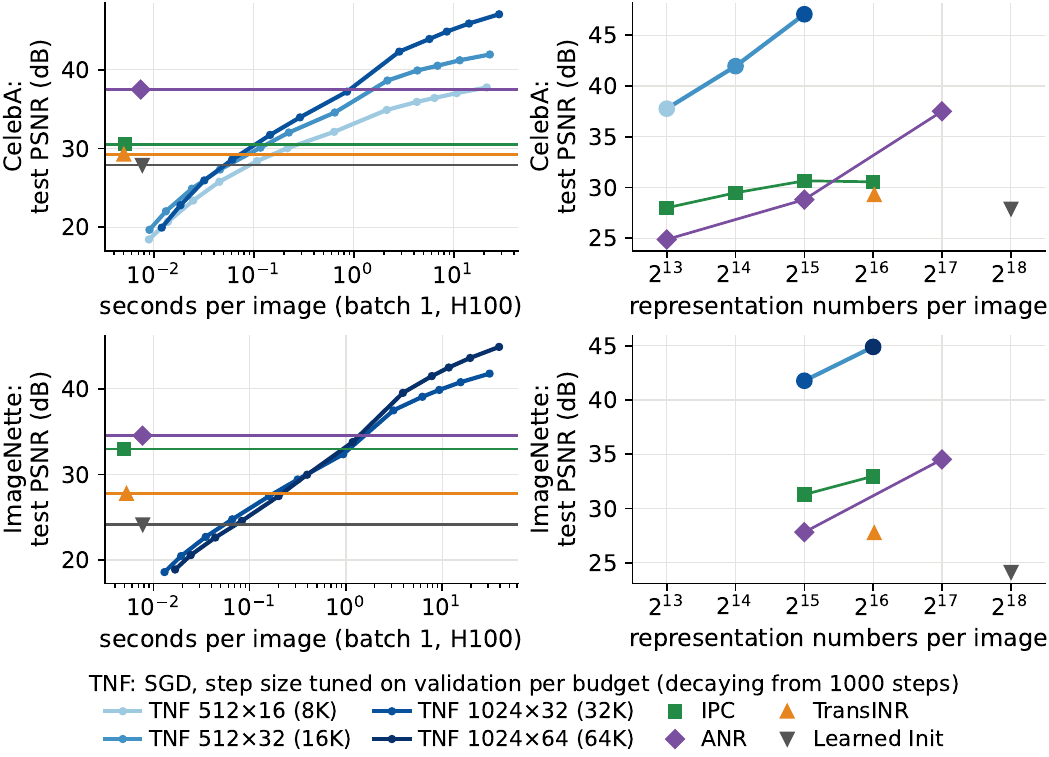}
\end{minipage}%
\hfill
\begin{minipage}[c]{0.46\linewidth}
    \centering
    \setlength{\tabcolsep}{1pt}
    \begin{tabular}{@{}c@{\hspace{2pt}}c@{}}
    \includegraphics[width=0.49\linewidth]{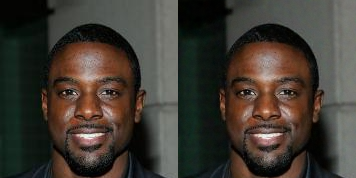} &
    \includegraphics[width=0.49\linewidth]{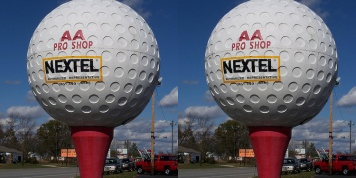} \\[1pt]
    \includegraphics[width=0.49\linewidth]{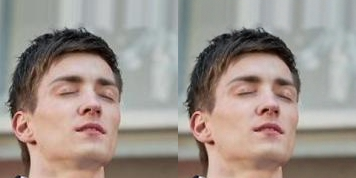} &
    \includegraphics[width=0.49\linewidth]{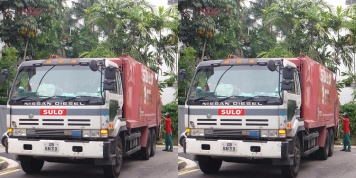} \\[1pt]
    \includegraphics[width=0.49\linewidth]{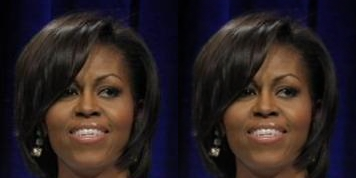} &
    \includegraphics[width=0.49\linewidth]{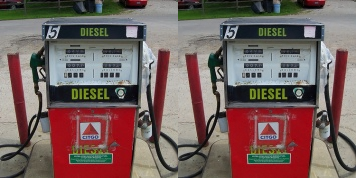}
    \end{tabular}
\end{minipage}
\caption{Image reconstruction on CelebA and ImageNette (100 test images). Left: test PSNR against seconds per image (batch 1, H100); TNF: one curve per representation size, gradient descent on the tokens with the step size selected on validation images for each budget, up to 10\,000 steps; baselines at their feed-forward latency. Middle: test PSNR at 10\,000 steps against the number of representation values per image; IPC and ANR at several sizes, Learned Init with all INR weights as its representation. All baselines are trained on the same training images. Right: example reconstructions with $512 \times 32$ tokens, ground truth (left) and TNF output (right) in each pair, left column CelebA, right column ImageNette.}
\label{fig:results_recon}
\end{figure}

Figure~\ref{fig:results_recon} reports the test PSNR against the time spent per image and against the size of the representation. With \(512 \times 16\) tokens, i.e.\ 8K numbers per image and a 2M-parameter decoder, TNF reaches 37.8\,dB on CelebA (37.6\,dB on average over three training seeds), on par with the 37.5\,dB of ANR with 131K numbers per image and above the 30.6\,dB of IPC and 29.3\,dB of TransINR, whose encoders have 44M parameters; with \(1024 \times 32\) tokens it reaches 47.1\,dB. On ImageNette, \(1024 \times 32\) and \(1024 \times 64\) tokens give 41.8 and 44.9\,dB against 33.0, 27.7 and 34.5\,dB for IPC, TransINR and ANR. The price is test-time computation: the encoders produce their representation in 5-8\,ms per image, whereas TNF passes IPC and TransINR after about 0.3\,s per image on CelebA (1\,s on ImageNette), passes ANR after about 0.9\,s (1.6\,s) with \(1024 \times 32\) tokens, and reaches the values above after 10\,000 steps, 21-39\,s per image as plotted (34-77\,s in strict fp32, Table~\ref{tab:imgcost}). Beyond the quantitative gains, TNF reconstructions exhibit strong perceptual quality and sharpness. Even with compact token representations, the model captures high-frequency structures such as facial contours, texture, and edges.

\paragraph{Token attention and generative modeling.}

\begin{figure}[t]

    \centering
    \begin{minipage}{0.65\linewidth}
    \centering
    \includegraphics[width=0.16\linewidth]{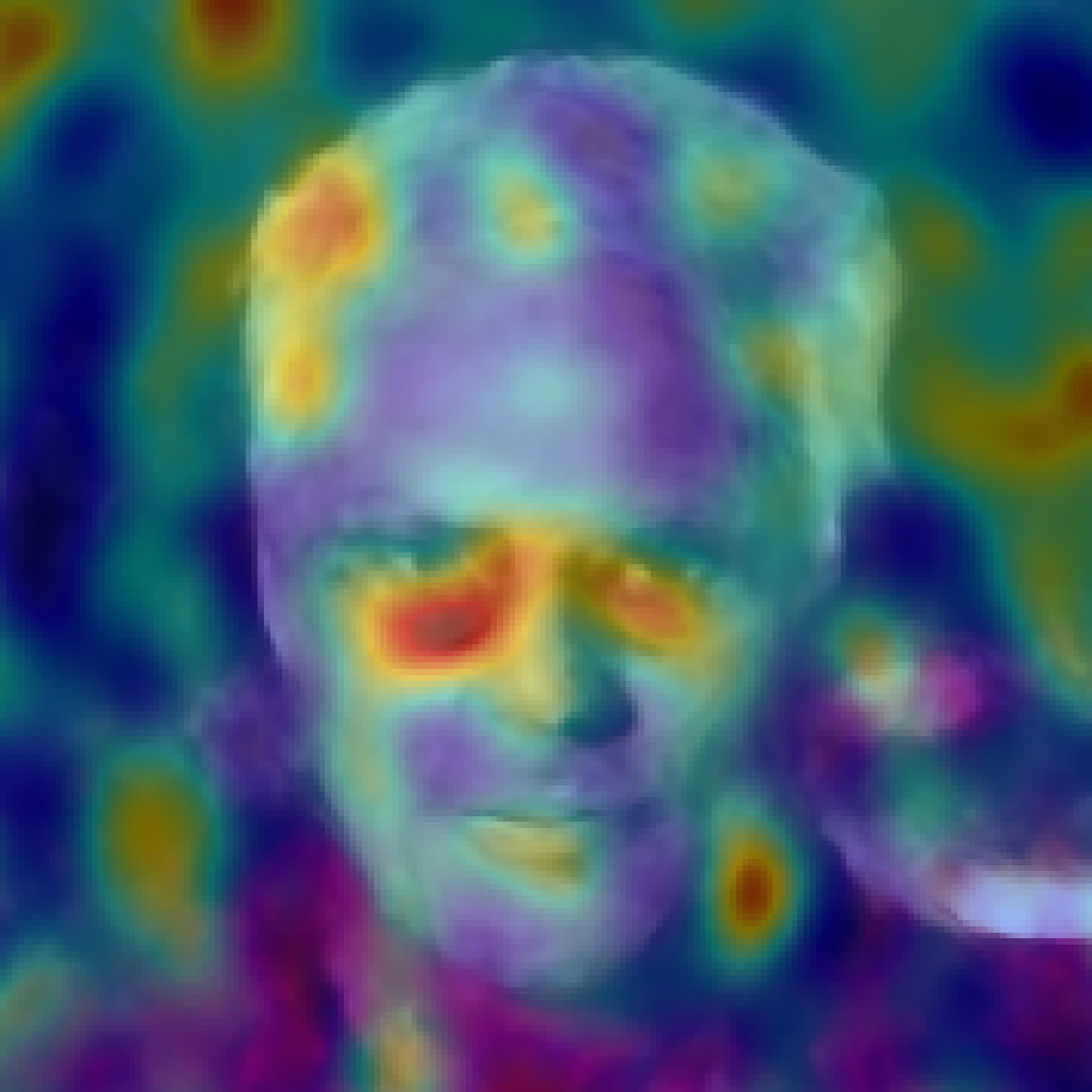}%
    \includegraphics[width=0.16\linewidth]{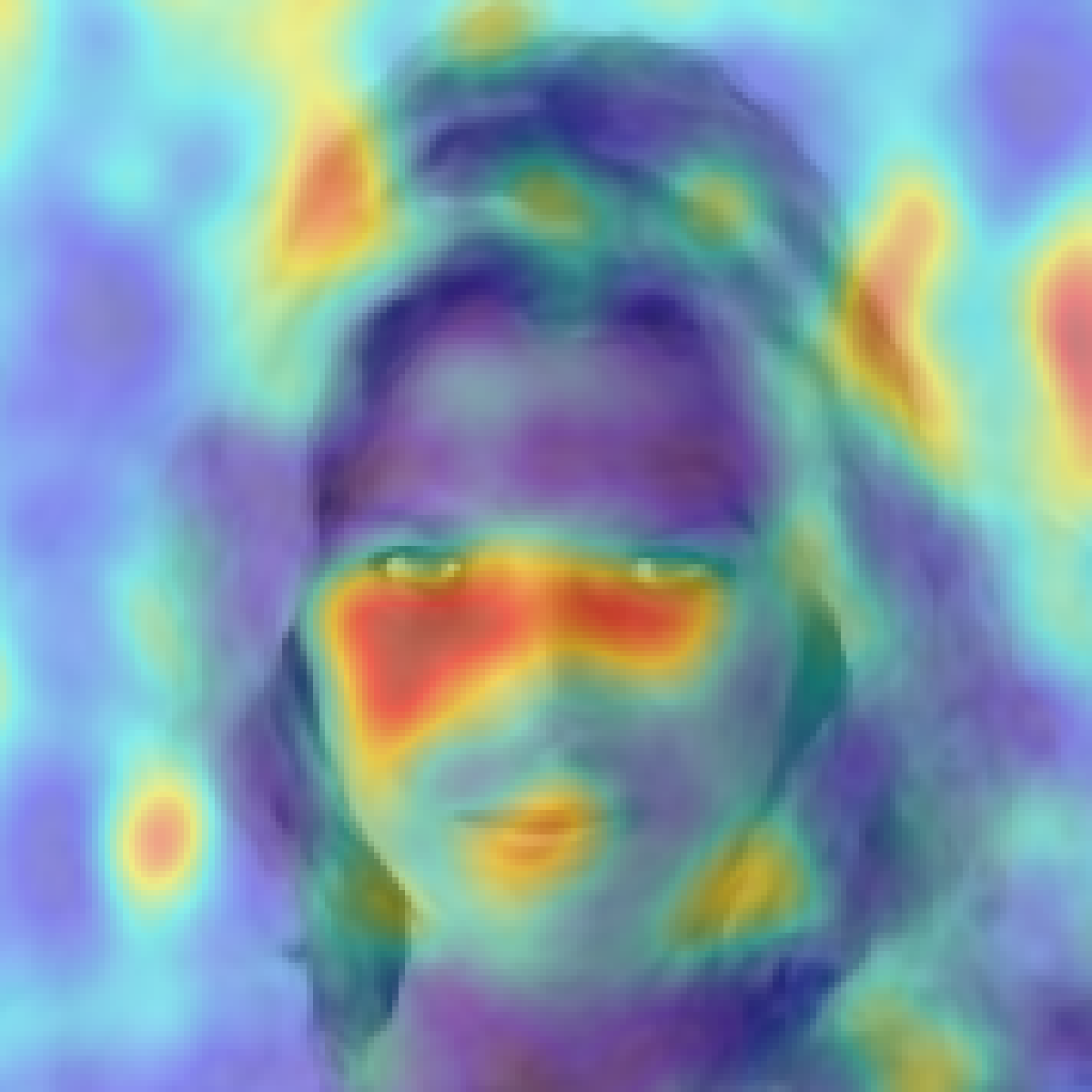}%
    \includegraphics[width=0.16\linewidth]{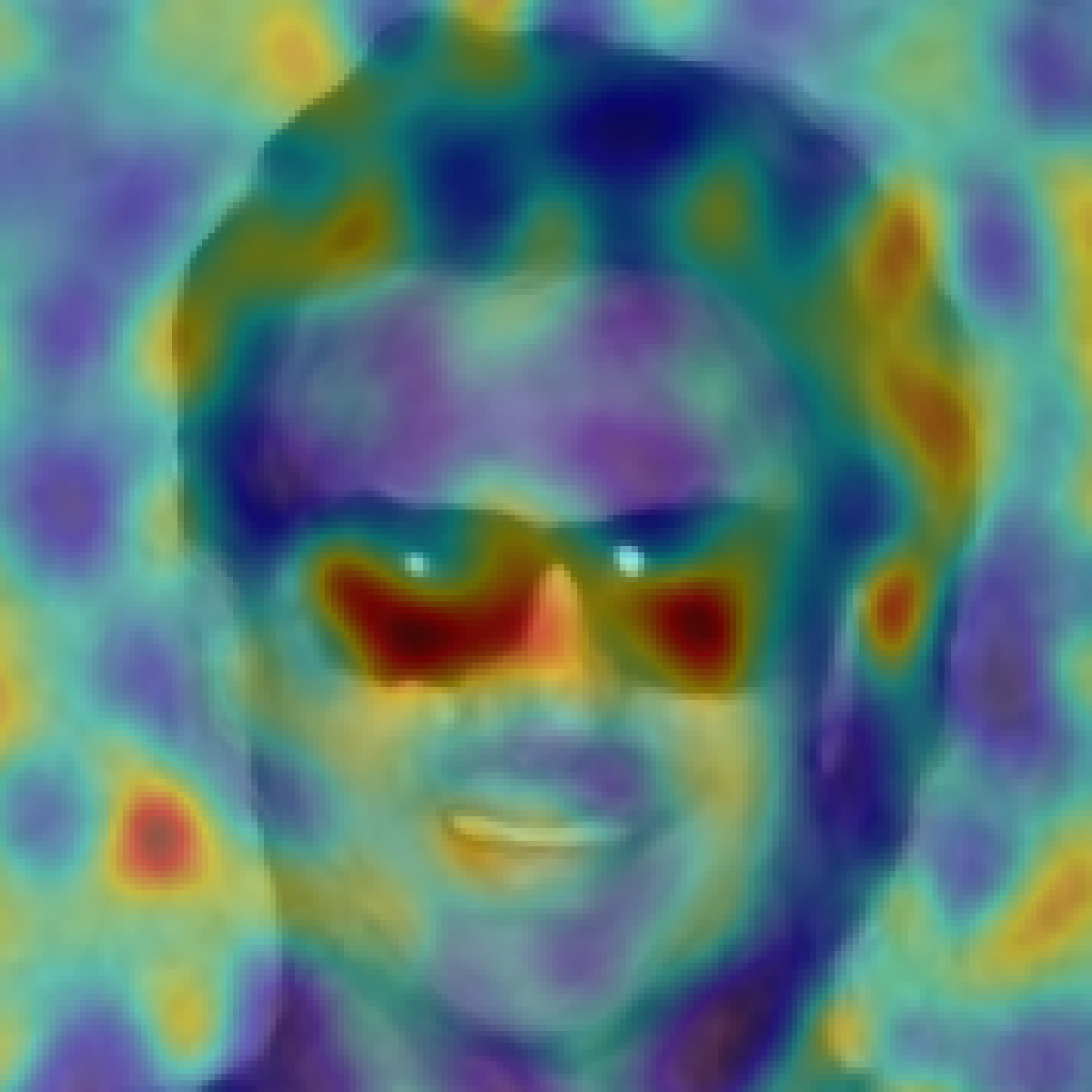}%
    \includegraphics[width=0.16\linewidth]{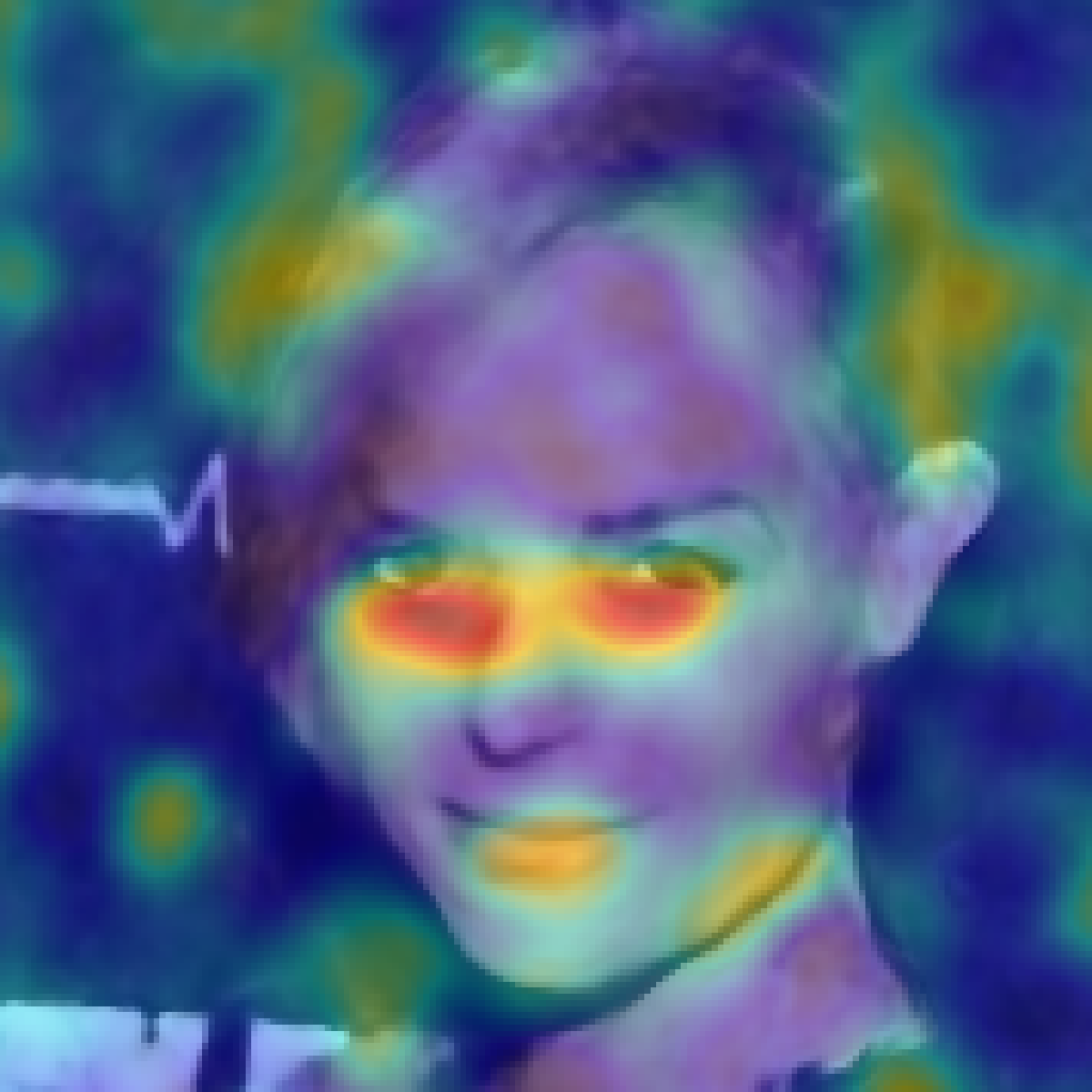}%
    \includegraphics[width=0.16\linewidth]{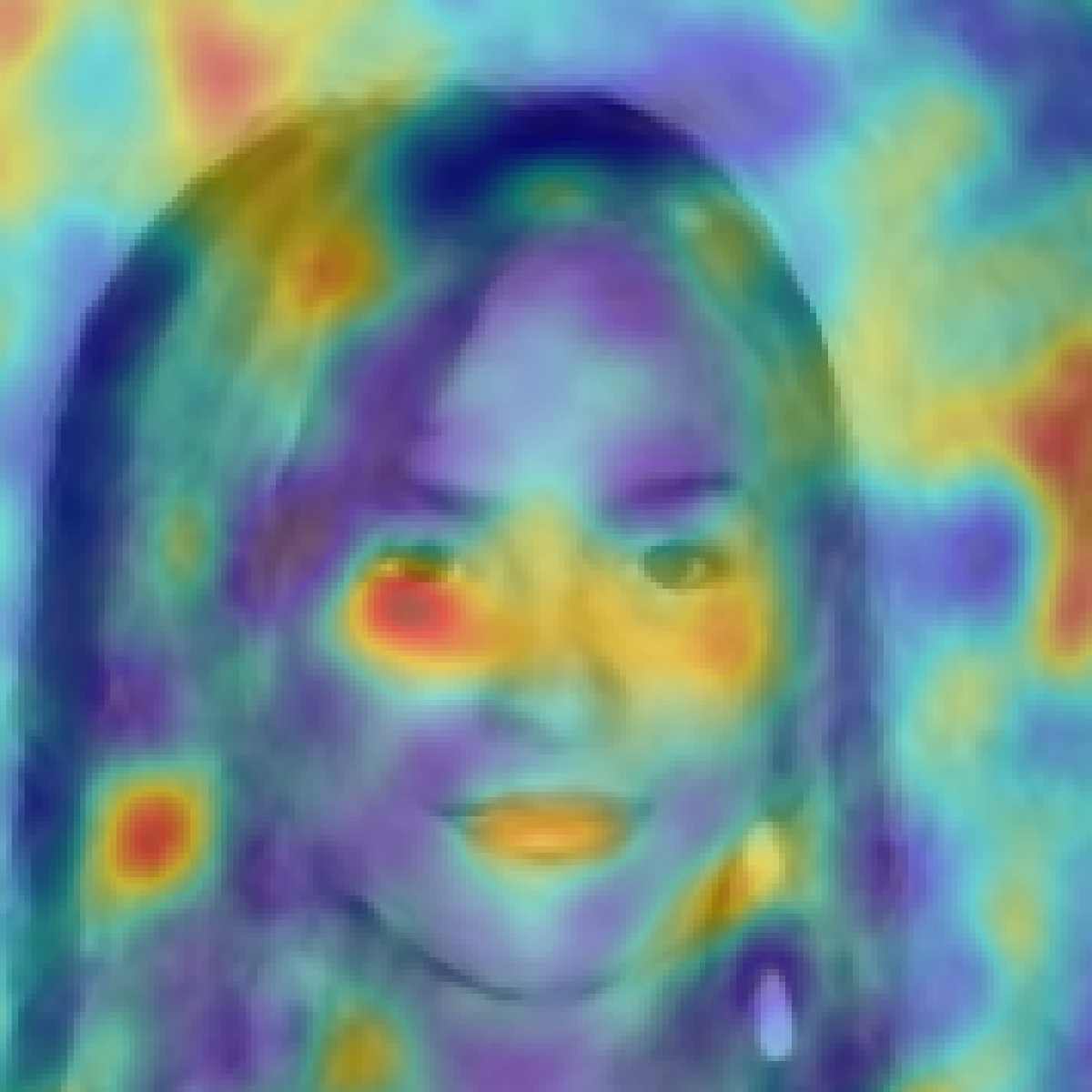}%
    \includegraphics[width=0.16\linewidth]{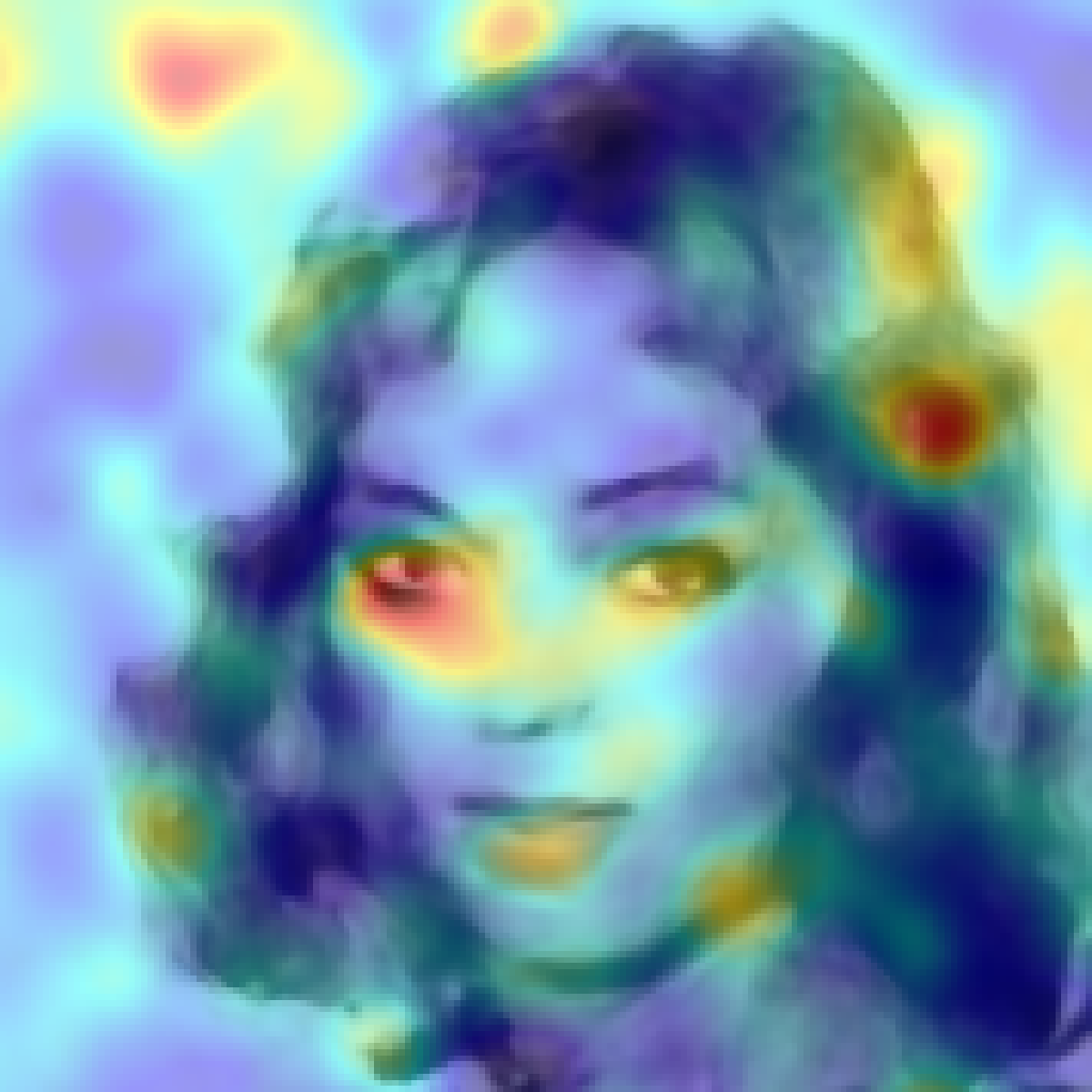}\\
    \includegraphics[width=0.16\linewidth]{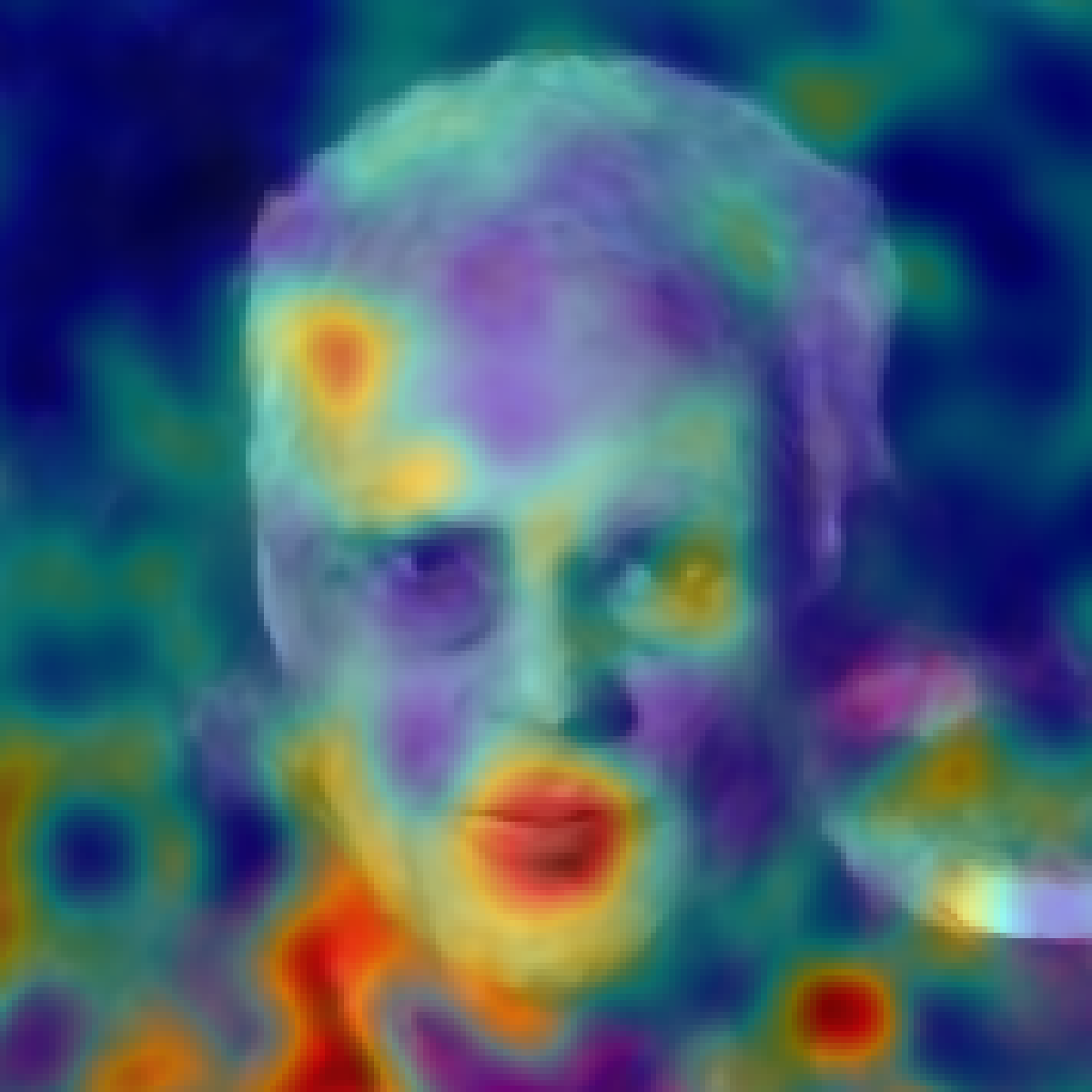}%
    \includegraphics[width=0.16\linewidth]{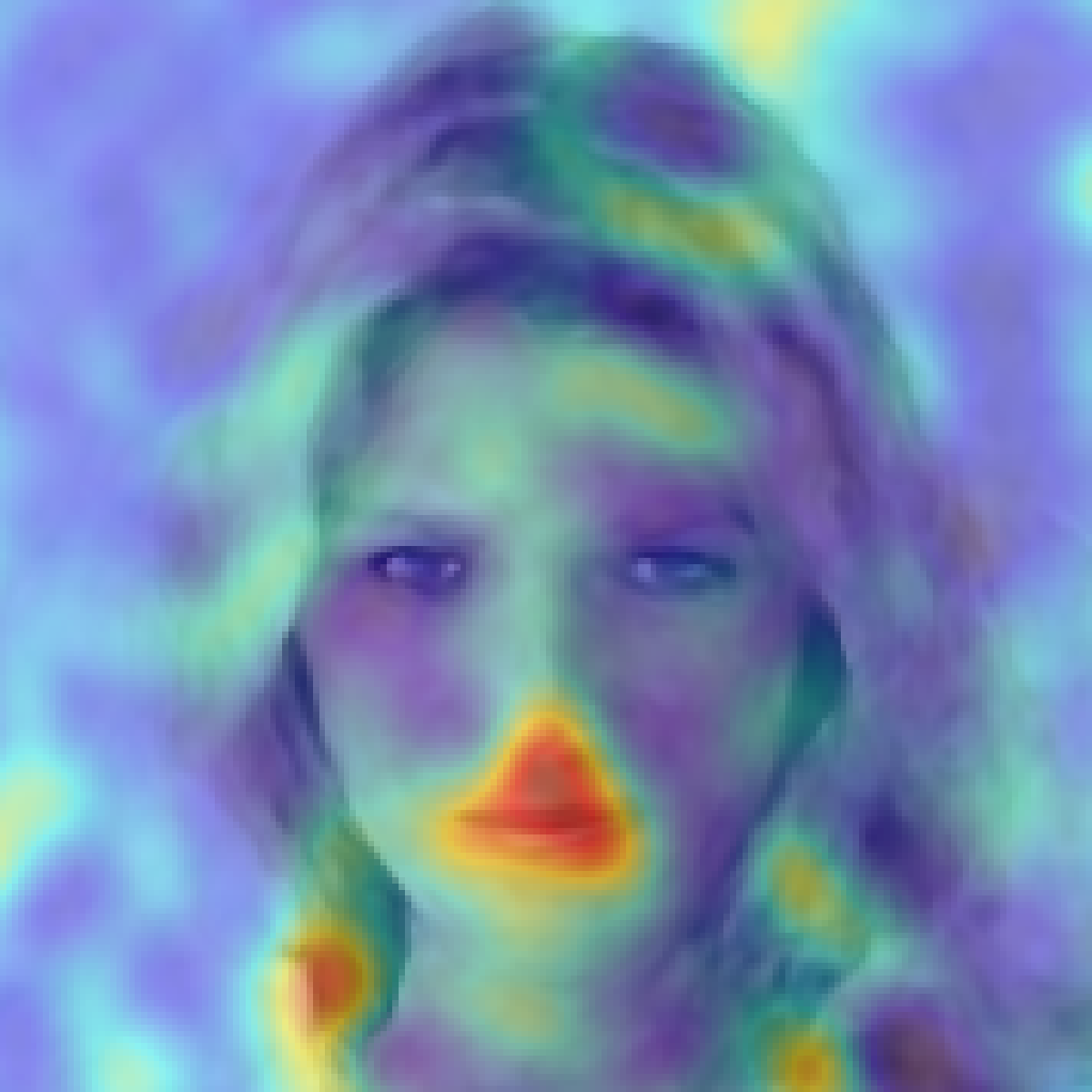}%
    \includegraphics[width=0.16\linewidth]{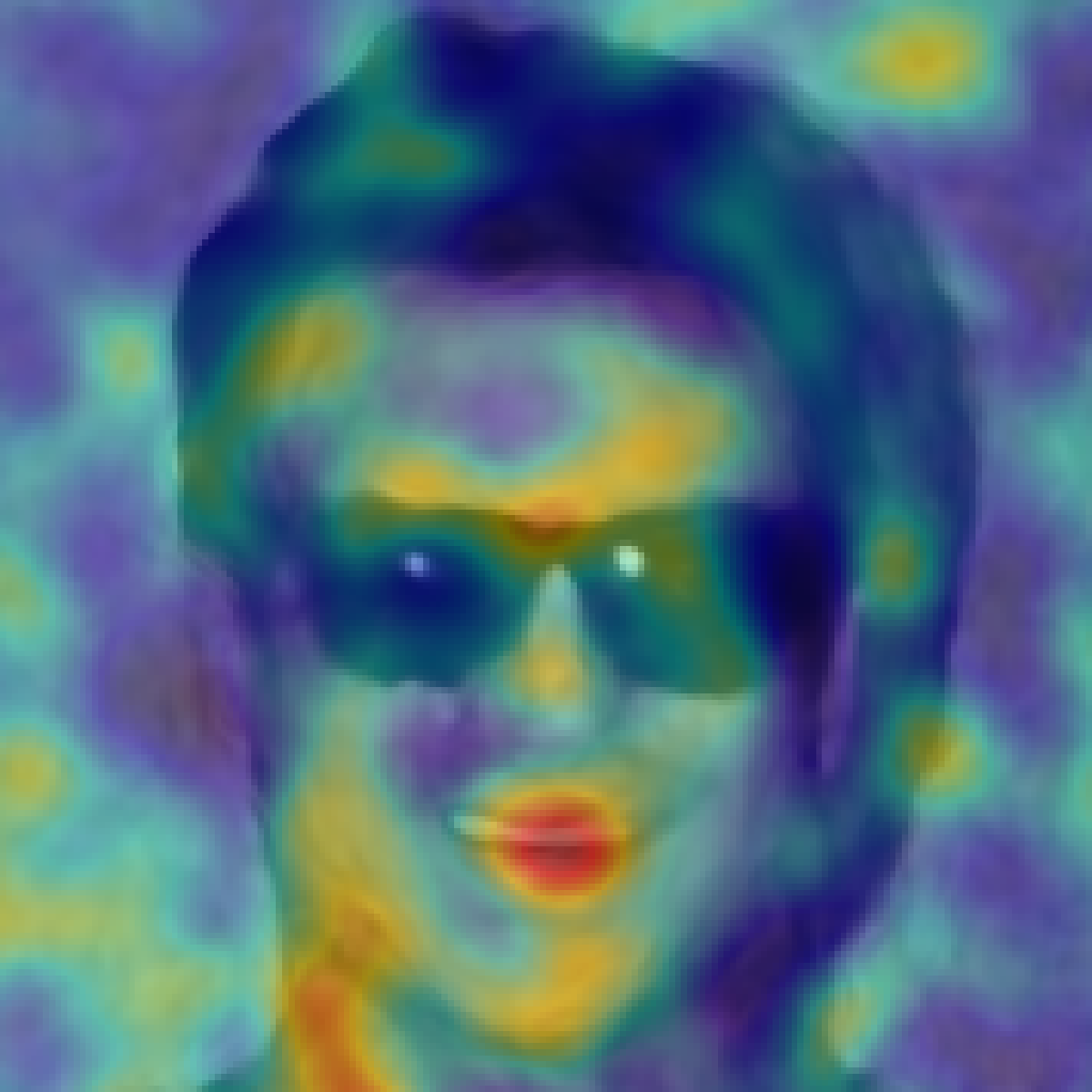}%
    \includegraphics[width=0.16\linewidth]{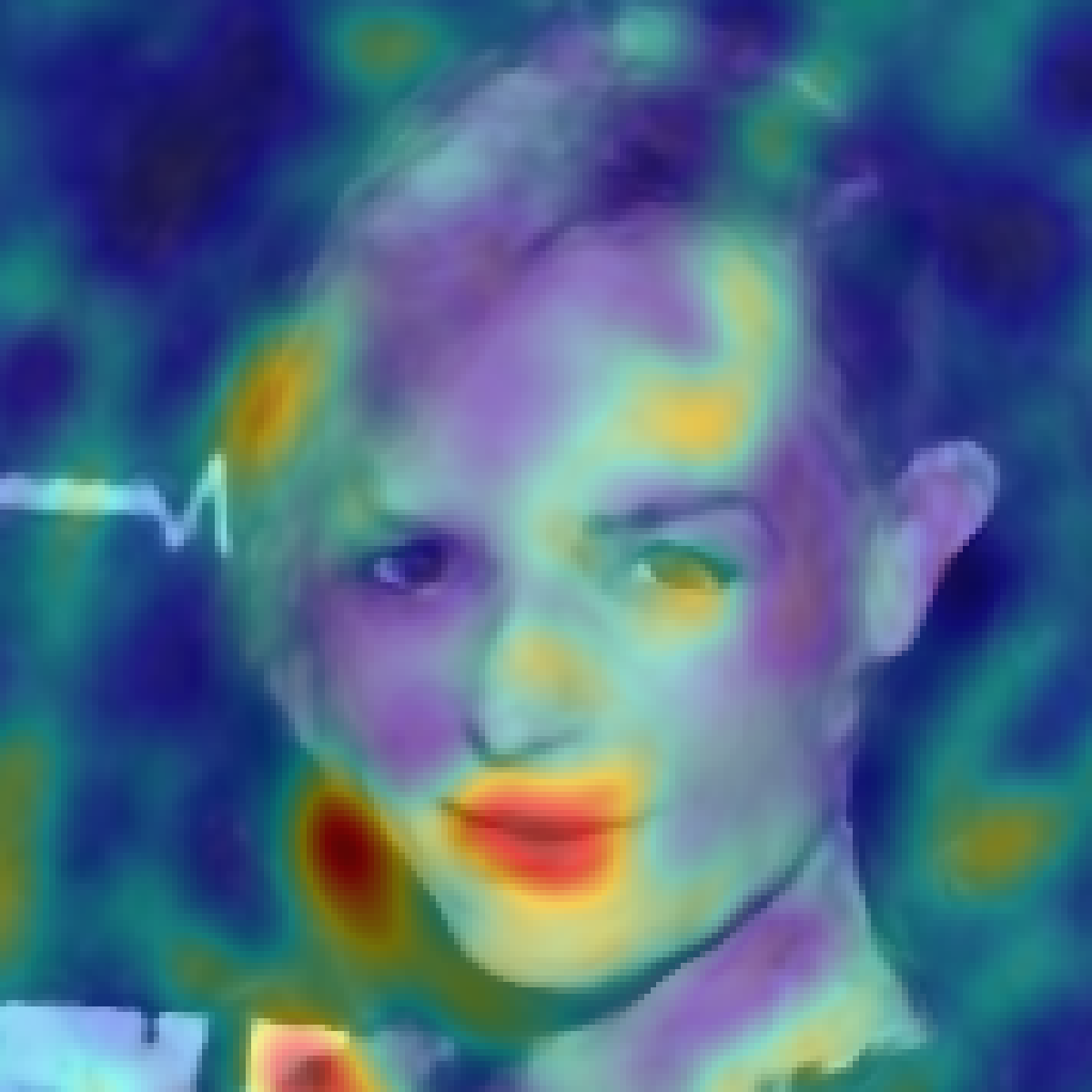}%
    \includegraphics[width=0.16\linewidth]{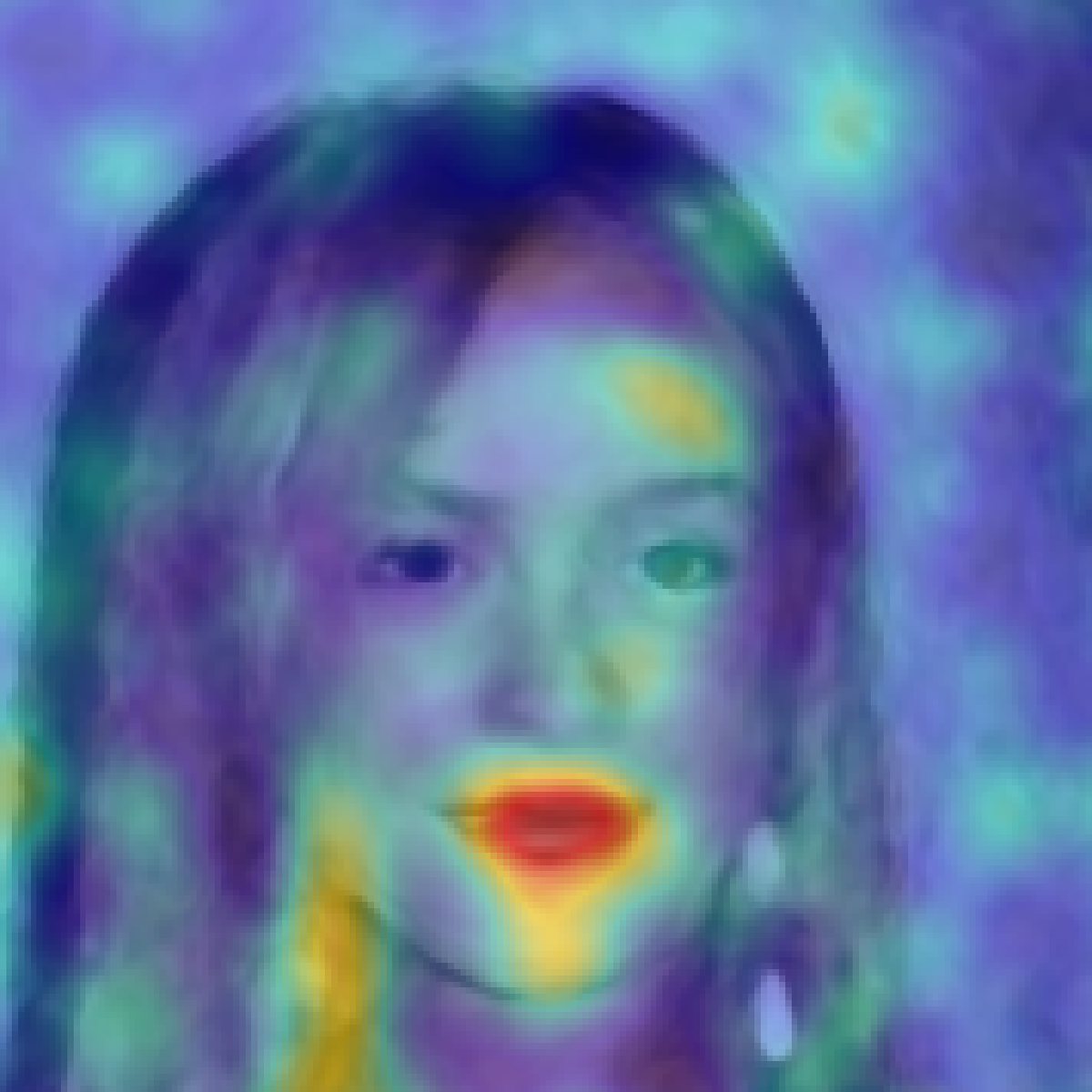}%
    \includegraphics[width=0.16\linewidth]{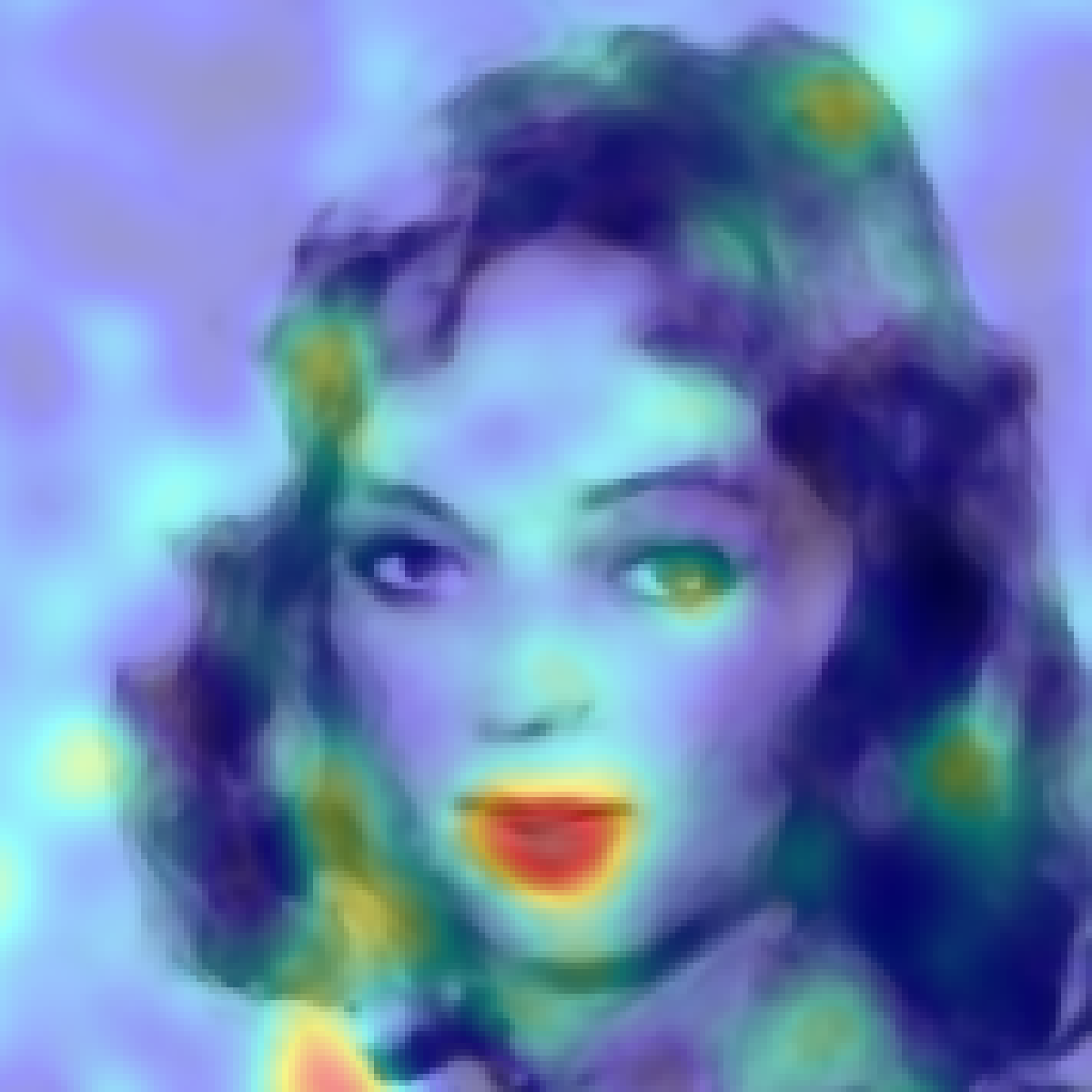}
    \end{minipage}%
    \hfill
    \begin{minipage}{0.33\linewidth}
    \centering
    \footnotesize
    \setlength{\tabcolsep}{4pt}
    \begin{tabular}{lcc}
    \toprule
    Model & Tokens & Instance share \\
    \midrule
    TNF & $512 \times 16$ & 53.0\% \\
    TNF & $64 \times 32$ & 50.0\% \\
    ANR & $256 \times 512$ & 0.1\% \\
    ANR & $64 \times 512$ & 0.5\% \\
    \bottomrule
    \end{tabular}
    \end{minipage}
    \caption{Token attention on CelebA. Left: cross-attention heatmaps for two representative tokens from a 16-token model; each row tracks a single token across six different held-out images (columns). Without spatial supervision, individual tokens attend to similar regions across images, such as the area beneath the eyes and the mouth. Right: the instance-dependent share of the cross-attention map variance, i.e.\ the fraction of a token's attention pattern that changes between test images, averaged over tokens, for TNF and for the encoder-based ANR (measures defined in Appendix~\ref{app:tokspec}). Full per-token visualizations across all tokens and more held-out images are provided in Appendix~\ref{appendix_2d_image_modeling}.
    }
    \label{fig:2d_specialization}
\end{figure}

Beyond reconstruction quality, TNF tokens exhibit both content-adaptive attention and strong generative potential. Figure~\ref{fig:2d_specialization} visualizes cross-attention heatmaps from a CelebA model trained with 16 tokens. Despite the absence of spatial supervision, individual tokens attend to similar regions across images. Additional attention visualizations across all tokens and held-out images are provided in Appendix~\ref{appendix_2d_image_modeling}.
To quantify how this attention depends on the image, we record the cross-attention map of every token on every test image and split it into its mean over the test set, which is the region the token is responsible for, and an instance-dependent part. The table in Figure~\ref{fig:2d_specialization} reports the instance-dependent share of the map variance on CelebA, i.e.\ how much of a token's attention pattern changes with the content of the image: 50-53\% for TNF, against at most 0.5\% for the encoder-produced tokens of ANR, which are tied to fixed patches. 

\begin{figure}[t!]
    \centering    
    \includegraphics[width=0.75\linewidth]{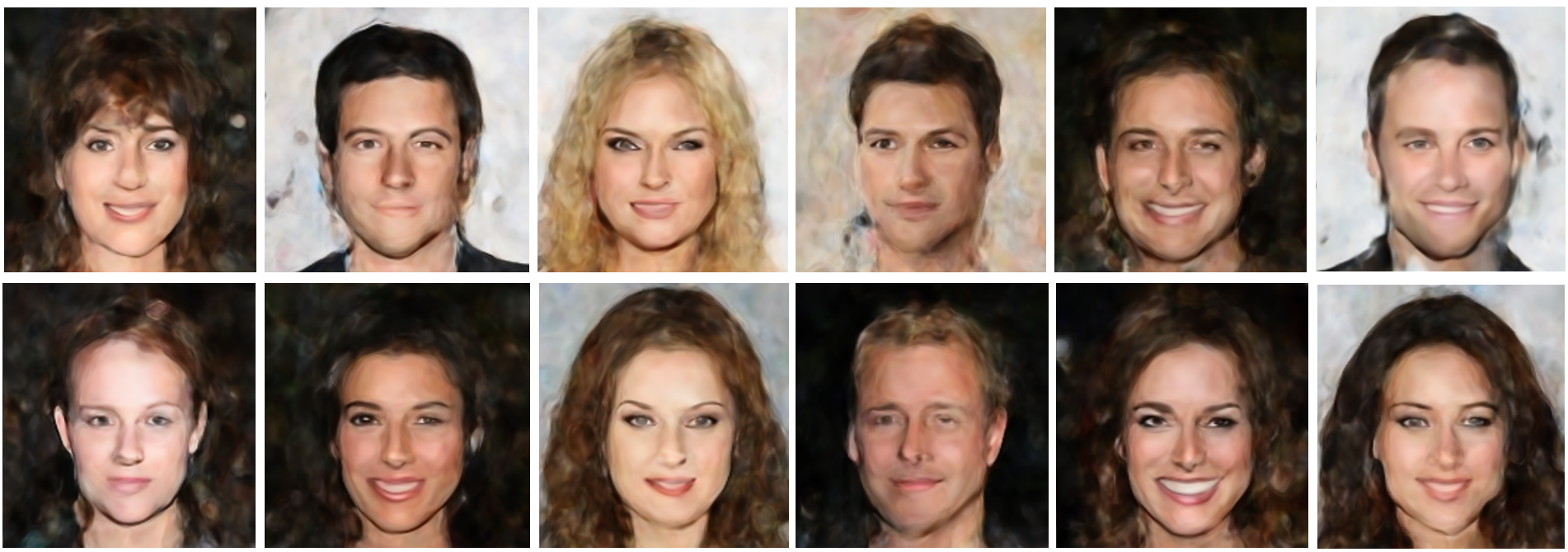}
    \caption{Unconditional image samples from a Diffusion Transformer (DiT) trained directly on compact ($64\times32$) TNF token sets, decoded back to images through the shared decoder. The resulting samples are diverse and coherent, indicating that the learned token space can serve as a latent for downstream generative modeling. %A nearest-neighbor memorization check is provided in Appendix~\ref{appendix_2d_image_modeling}.
  }
\label{fig:2d_gen}
\end{figure}

We evaluate the expressiveness of the learned token space by training a Diffusion Transformer (DiT)~\citep{Peebles2022DiT} directly on compact token representations (\(64 \times 32\)). Figure~\ref{fig:2d_gen} shows generated samples obtained by decoding the generated tokens through the shared TNF network. The resulting images are diverse and coherent, indicating that compact token representations can serve as a latent space for generative modeling.

To assess memorization, Appendix~\ref{appendix_2d_image_modeling} compares generated samples with their nearest neighbors in the training set. The clear visual differences suggest that the samples shown are not copies of their nearest training examples.


\subsection{3D Scene Reconstruction}

We evaluate TNF on neural scene reconstruction using the car category from the ShapeNet SRN dataset~\citep{sitzmann2020scenerepresentationnetworkscontinuous}. The dataset contains approximately 3K car scenes, each observed from 250 viewpoints. Each scene is represented by a compact set of learned tokens and modeled through a light field representation~\citep{DBLP:journals/corr/abs-2106-02634}, where pixels across viewpoints are addressed by their corresponding rays \(x=(\mathbf{o},\mathbf{d}) \in \mathbb{R}^6\), consisting of camera origin and viewing direction.

This formulation represents a 3D scene as a continuous function over ray space. As in the previous domains, tokens summarize the scene while continuous coordinate queries extract signal values through cross-attention. Unlike NeRF-style pipelines, this approach does not require volumetric rendering, explicit geometry, spatial grids, or scene-specific encoders.

The dataset provides RGB images from multiple viewpoints around each object. During training, we randomly sample batches of rays and supervise each query with its corresponding ground-truth pixel color. Detailed architectural and optimization settings are provided in Appendix~\ref{appendix_3d_reconstruction}.

Once optimized, the learned tokens serve as a compact reusable representation of the scene and can be used to reconstruct training views or synthesize novel viewpoints.

\begin{figure}[t]
\centering
\small{\hspace{0.1cm} Training view reconstruction\hspace{1.5cm}      \quad \hspace{0.7cm} Novel view synthesis} \\
\includegraphics[width=1.0\linewidth]{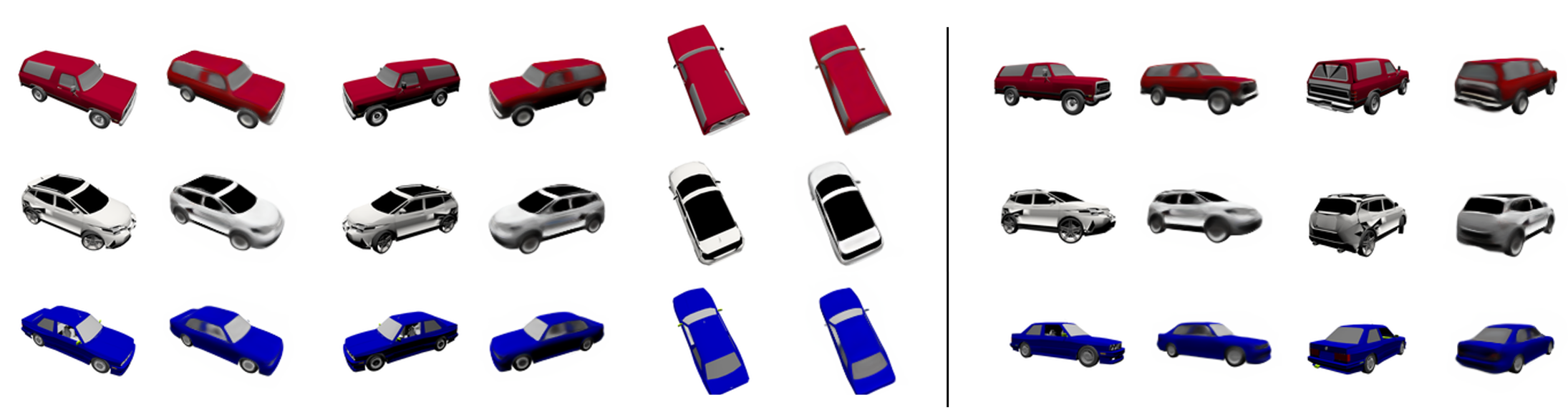}
\caption{3D reconstruction on the ShapeNet SRN car category. Left block: reconstruction of training viewpoints; right block: novel-view synthesis from held-out viewpoints. In each pair the ground-truth view is on the left and the TNF rendering on the right. All scenes share a single coordinate-conditioned network and differ only in their per-scene tokens, with no volumetric rendering, explicit geometry, or scene-specific encoders.
  } 
\label{fig:reconstruction3d}
\end{figure}

\textbf{Qualitative Results.}
Figure~\ref{fig:reconstruction3d} shows both training-view reconstruction and novel-view synthesis results. Despite the compact token representation, TNF produces coherent and detailed renderings across viewpoints. Importantly, all scenes share the same coordinate-conditioned network while differing only in their token representations. These results demonstrate that TNF can model complex 3D appearance and geometry without explicit 3D supervision, mesh representations, or volumetric rendering pipelines.

\begin{figure}[t]

    \centering
    \begin{minipage}[c]{0.52\linewidth}
    \centering
    \includegraphics[width=\linewidth]{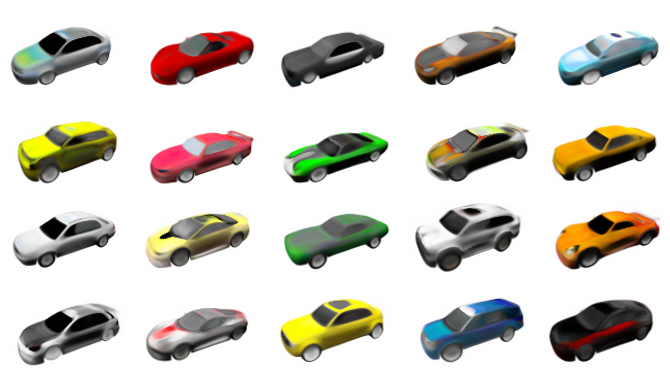}
    \end{minipage}%
    \hfill\vrule\hfill
    \begin{minipage}[c]{0.46\linewidth}
    \centering
    \includegraphics[width=\linewidth]{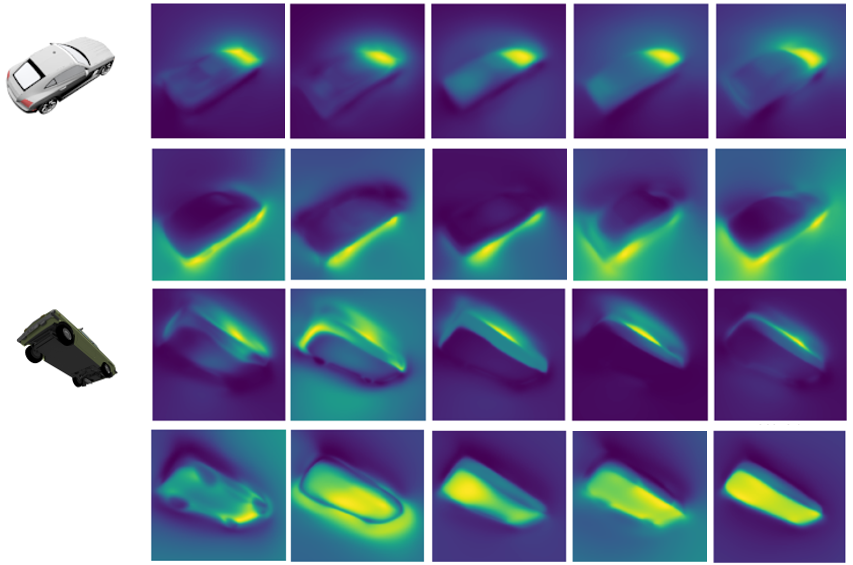}
    \end{minipage}
    \caption{Generation and token attention in 3D. Left: unconditional 3D scene samples from a Diffusion Transformer (DiT) trained on compact ($64\times32$) TNF scene tokens, decoded through the shared decoder; the samples exhibit coherent multi-view structure together with diverse geometry and appearance. Right: token attention in 3D. Each row corresponds to a different token, highlighting the regions of the car it attends to across multiple scenes (columns); the colored images on the left indicate the viewing angles of the corresponding scenes.
    }
    \label{fig:3dgen}
    \label{fig:token_spec_3d}
\end{figure}

\textbf{Generative Modeling.} %
To assess generative capabilities, we train a Diffusion Transformer (DiT)~\citep{Peebles2022DiT}, as for the 2D images, directly on compact scene token representations (\(64 \times 32\)). Figure~\ref{fig:3dgen} presents generated scenes obtained by decoding the generated tokens through the shared TNF network. The resulting samples exhibit coherent multi-view structure together with diverse geometry and appearance, indicating that TNF tokens can serve as a latent space for generative 3D scene modeling.

\textbf{Token attention.}  
Figure~\ref{fig:token_spec_3d} illustrates that even in 3D, individual tokens tend to focus on distinct parts of the scene. Each row corresponds to a specific token, and columns show different car scenes from the SRN dataset. Notably, despite being trained without supervision, tokens attend to particular regions (e.g., roof, wheels, or headlights). In 3D this evidence is qualitative only.

\section{Conclusion and outlook}
\label{sec:conclusion}

We introduced \textbf{Tokenized Neural Fields (TNF)}, a unified framework for representing continuous signals through compact sets of learnable tokens optimized against a shared coordinate-conditioned decoder. Across 1D functions, 2D physical fields (Navier-Stokes fluid dynamics and simulated black-hole imaging), ERA5 weather reanalysis, 2D natural images, and 3D scenes, TNF achieves high-fidelity reconstruction with substantially fewer representation values per instance and a much smaller shared model than encoder-based baselines, and outperforms grid-based tokenization and per-instance fits in the sparse-observation regimes that are characteristic of scientific data.

Our experiments highlight three properties: (i) \emph{compactness}, with a higher reconstruction fidelity than encoder-based
     pipelines from much smaller representations, obtained by test-time optimization of the tokens (Figure~\ref{fig:results_recon}). (ii) \emph{architectural decoupling}, where a single shared coordinate-conditioned decoder serves arbitrarily many instances through compact
     per-instance tokens. The  decoupling separates
     dataset-level prior information, absorbed by the shared decoder, from per-instance information carried by the tokens. This lets TNF reconstruct signals robustly from highly sparse
     observations where grid-based methods that have a more constrained prior degrade (Figure~\ref{fig:sparse_barplots}). Using a learned prior over the tokens, we can also sample the posterior in cases where the observations leave the field ambiguous (Figure~\ref{fig:posterior}). (iii) \emph{emergent structure}, as token attention adapts to
     the content of a signal without explicit supervision (Figures~\ref{fig:2d_specialization}, \ref{fig:token_spec_3d}), yielding a token space that also serves as a latent
     for downstream generative modeling (Figures~\ref{fig:2d_gen}, \ref{fig:3dgen}).

The framework also inherits limitations: per-instance adaptation requires gradient-based optimization, which introduces inference-time latency relative to encoder-based one-shot inference (Figure~\ref{fig:results_recon}, Appendix~\ref{app:sparse}). While the proposed meta-learning approach offers faster inference, it may still benefit from stronger inductive biases within the gradient-based optimization process through amortized inference strategies (e.g. \cite{pmlr-v80-marino18a}).

A direction we have only begun to explore is \emph{probabilistic inference over the token space}. In many scientific inverse problems the observation alone does not pin down the underlying signal: a sparse set of weather stations is consistent with multiple plausible high-resolution fields, a partially observed fluid state with multiple coherent extrapolations, and a small set of viewpoints with multiple consistent 3D scenes. Section~\ref{sec:posterior} treats reconstruction as posterior inference over tokens by combining the TNF decoder with a learned prior over the token space, which gives posterior samples, uncertainty estimates and plausible imputation at 1-10\% observed points on three scientific datasets. Extending the posterior setting to more observation patterns and realistic forward models, are natural next steps. This combination of compact, structured representations with token-space probabilistic inference offers a path towards uncertainty-aware reconstruction and analysis in the sparse and scattered observation regimes that characterize scientific imaging and modeling.

\section*{Data availability statement}
All datasets used in this work are publicly available: the simulated black hole images from~\citet{karras_blackhole_dnn_github}, the Navier-Stokes vorticity snapshots, generated with the solver included in our code following the setup of~\citet{shi2025meshinformed}, the ERA5 reanalysis from the Copernicus Climate Data Store~\citep{hersbach2020era5}, CelebA~\citep{liu2015faceattributes}, ImageNette~\citep{howard2018imagenette} and the ShapeNet SRN cars~\citep{sitzmann2020scenerepresentationnetworkscontinuous}. The code that trains and evaluates every model and reproduces every figure and table of this paper, together with the data preparation scripts, the fixed test instances and masks, and the configurations of all runs, is available at \url{https://github.com/AzmiHaider92/tnf}.

\section*{Acknowledgments}
We gratefully acknowledge the funding provided by the Data Science Research Center (DSRC) at the University of Haifa.

{
    \small
    \bibliographystyle{plainnat}
    \bibliography{refs}
}

\newpage
\appendix

\clearpage
\appendix
\onecolumn  % <--- force single-column mode

\section{Decoder Implementation}
\label{app:implementation}

\begin{figure}[t]
\centering
    \includegraphics[width=0.9\linewidth]{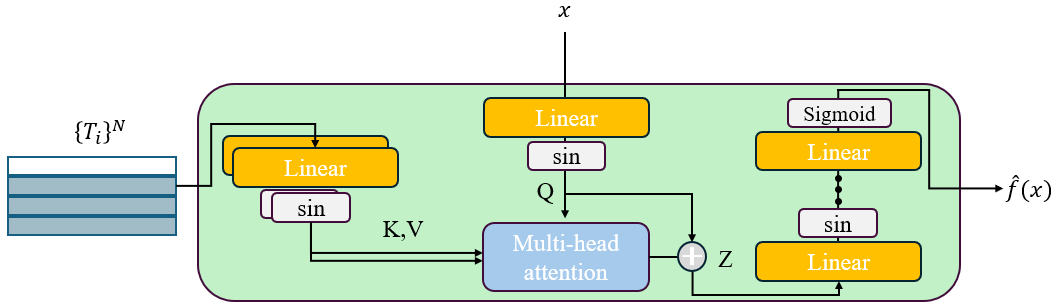}
  \caption{TNF: Our token-based coordinate-attention decoder. Each function $f$ is represented by a different set of tokens $\{T_i\}^N$, and can be evaluated at point $x$ using the decoder.}
  \label{fig:decoder}
\end{figure}

The decoder implementation is depicted in Fig.~\ref{fig:decoder}.

\textbf{1D signals.}
For scalar functions \( f : \mathbb{R} \rightarrow \mathbb{R} \), the coordinate \( x \) is used as a scalar query in a cross-attention module over the token set. The resulting embedding is then decoded through several layers, and projected back to a 1D scalar output.
Essentially, the decoder is a mapping between a sequence representation to a continuous signal. 

\textbf{2D signals: fields and images.}
In order to represent 2D signals such as physical fields or natural images (which can be seen as 2D fields of color), each coordinate \( x = (u, v) \), normalized to a fixed square such as \([-1,1]^2\), is used as a query into a cross-attention layer over the signal-specific token set. The resulting attended feature is decoded by an MLP to predict the values. This structure allows the model to generalize across instances while preserving spatial precision via coordinate querying and instance adaptation via tokens.

\textbf{High dimensional signals: light fields.}
Light fields~\citep{DBLP:journals/corr/abs-2106-02634} is a method to represent multiple views of 3D scenes. 
In this representation, pixels from the different views are represented by a ray \( x = (\mathbf{o}, \mathbf{d}) \in \mathbb{R}^6 \) (camera origin and direction). 
Essentially this is a continuous signal over a 6-dimensional space,  mapping the ray coordinate to a 3D color value. 
In our decoder, this ray representation is used to query the token set via cross-attention. To reconstruct an image of a 3D scene from a certain view, we query the model with the light field representation of all the pixels in the image. For each query, the output of the cross-attention is decoded into a pixel color. This enables reconstructing images of arbitrary views of a 3D scene without using geometry, encoders, or 3D grids. This method aligns closely with the 1D/2D cases, showing that TNF supports fully flexible geometry-free rendering from tokens.

\subsection{Cross-Attention Querying}
Cross-attention enables dynamically extracting relevant content from the token set into different locations in the continuous signal. Given a query coordinate \( x \in \mathbb{R}^{d_x} \), we compute:

\[
Q = \phi_q(x), \quad Q \in \mathbb{R}^{1 \times d_h}
\]
\[
K = \phi_k(T), \quad K \in \mathbb{R}^{N \times d_h}
\]
\[
V = \phi_v(T), \quad V \in \mathbb{R}^{N \times d_h}
\]

Here, \( T \in \mathbb{R}^{N \times d_t} \) is the set of learnable tokens for an instance, \( d_t \) is the token dimensionality, \( d_h \) is the attention hidden dimension, and \( N \) is the number of tokens.

We then compute the scaled dot-product attention:

\[
A = \mathrm{softmax} \left( \frac{QK^\top}{\sqrt{d_h}} \right), \quad A \in \mathbb{R}^{1 \times N}
\]
\[
Z = AV + Q, \quad Z \in \mathbb{R}^{1 \times d_h}
\]

The attention output \( Z \) is passed through a small final MLP to produce the final prediction (e.g., RGB value or scalar signal). This querying formulation follows the original Transformer attention mechanism \cite{DBLP:journals/corr/VaswaniSPUJGKP17}, adapted to continuous-coordinate domains through instance-specific token sets.

\section{Evaluation Protocol and Metrics}
\label{app:protocol}

\paragraph{Datasets and splits.} Black hole: 28{,}000 training and 2{,}040 test images of $28 \times 28$ pixels; Navier-Stokes: 50{,}000 training and 10{,}000 test vorticity snapshots, resized to $28 \times 28$; ERA5: 34{,}560 training, 17{,}472 validation and 17{,}280 test snapshots of the four variables on the $41 \times 41$ grid, of which the 1{,}245 points inside the inscribed circle are used; 1D wave: functions drawn on the fly from the generative process of Section~\ref{sec:experiments}, 1{,}000 points each. For black hole and Navier-Stokes, 1{,}000 instances of the training split are held out as the validation set and excluded from training. Every method is evaluated on the same 1{,}000 test instances per dataset, drawn once at random from the test split; hyperparameters, the number of test-time adaptation steps $K$ and the settings of the baselines are selected on the 1{,}000 validation instances (per-instance SIREN: 100 of them), which are used neither for training nor for testing. CelebA: 10{,}000 training, 100 validation and 100 test images drawn at random from the dataset, pairwise disjoint; ImageNette: the 9{,}469 official training images, with 100 validation and 100 test images drawn from the official validation split.

\paragraph{Observation masks.} For a density of $d\%$, each instance observes $n = \mathrm{round}(d P / 100)$ of its $P$ grid points, drawn uniformly without replacement, once per instance and density and shared by every method and seed: 1{,}000 / 500 / 200 / 100 / 50 points on the 1D wave, 784 / 392 / 157 / 78 / 39 / 16 / 8 on black hole and Navier-Stokes, and 1{,}245 / 622 / 249 / 124 / 62 / 25 / 12 on ERA5 at 100 / 50 / 20 / 10 / 5 / 2 / 1\%. During training the number of observed points is drawn uniformly between 50 and $P$ for every batch. For the robustness study (Figure~\ref{fig:sparse_patterns}), clustered masks draw the same number of points with probability proportional to a three-component Gaussian mixture over the domain (random centers, standard deviation 0.15 of the domain width); hole masks leave a random axis-aligned rectangle covering 25\% of the domain unobserved and observe $\mathrm{round}(0.1\,P)$ of the points outside it; noisy masks add Gaussian noise of standard deviation $0.1\,\sigma_y$ to the observed values, with $\sigma_y$ the standard deviation of the signal.

\paragraph{Metrics.} Reconstruction error is the mean squared error between the prediction on the full grid (all $P$ points, observed ones included) and the clean signal, in the normalized units of the data, averaged over the test instances and, for ERA5, over its four variables. For images, PSNR is $-10 \log_{10}$ of the mean squared error over all pixels of the $178 \times 178$ image with values in $[0, 1]$ and the prediction clamped to that range, averaged over the 100 test images. For the probabilistic results, every method provides a Gaussian predictive distribution $\mathcal{N}(\mu(x), s(x)^2)$ per grid point. For TNF this Gaussian is estimated from the posterior samples: its mean and variance are those of the 32 decoded samples at the point, plus a per-point variance term that accounts for the decoder's own reconstruction error, estimated from the squared residuals of the posterior mean at the observed points; the GP and the neural processes provide their predictive mean and standard deviation directly. The CRPS is evaluated in closed form, $\mathrm{CRPS} = s\,[z(2\Phi(z) - 1) + 2\varphi(z) - 1/\sqrt{\pi}]$ with $z = (y - \mu)/s$, the coverage is the fraction of grid points whose true value lies inside $\mu \pm 1.645\,s$, and the posterior-mean MSE is the reconstruction error of $\mu$; all three are averaged over the grid points and the test instances. Test-time cost is the wall-clock time per instance from the observations to the prediction on the full grid, at batch size 1 on an idle NVIDIA H100 in fp32 (GP: float64), after 20 warm-up instances, median over 100 test instances; for the posterior samplers it includes all 32 samples of an instance.

\paragraph{Seeds.} In the sparse-reconstruction and posterior experiments (1D wave, black hole, Navier-Stokes and ERA5), every learned model is trained with three seeds, and every number is the mean over seeds with the standard deviation as error bar (per-instance SIREN: three fitting seeds; GP: three fitting seeds for the hyperparameters). The image and 3D models are single training runs, except CelebA $512 \times 16$, which has three (Appendix~\ref{appendix_2d_image_modeling}). On the 1D wave, training at the selected learning rate can collapse to a constant prediction; a run that ends with a training loss above 0.015 (about a quarter of the signal variance) is restarted with a new seed, together with its grid baseline. This occurred in one run. The outer optimization uses gradient-norm clipping at 1.0 (none on Navier-Stokes).

\section{Experiment Details and More Results}
\label{app:exp_details}

This appendix provides implementation and optimization details for all experiments presented in the paper. Across all domains, TNF represents each instance using a compact set of learnable tokens together with a shared coordinate-conditioned decoder. The decoder parameters are shared across all instances, while only the tokens are instance-specific.

Unless otherwise stated, coordinates are projected into an attention space and queried against the token set through cross-attention layers. The attended features are then decoded using multilayer perceptrons with sinusoidal activations. All models are trained using Adam. Table~\ref{tab:all_exp_details} summarizes the architectural configurations and optimization settings used across all experimental domains.

\begin{table}[t]

\centering
\footnotesize
\setlength{\tabcolsep}{3pt}
\caption{Architecture and optimization details across domains. \(N_t\) denotes the number of tokens and \(d_t\) the token dimension. CA denotes cross-attention blocks. For the meta-learned models (1D wave, black hole, Navier-Stokes, ERA5) the token column gives the inner-loop step size and number of steps used in training, and the tokens are adapted with $K = 20$ steps at test time; for the auto-decoded models it gives the Adam learning rate of the tokens in training and the number of test-time optimization steps (plain gradient descent for the images, Appendix~\ref{appendix_2d_image_modeling}). Net LR is the Adam learning rate of the decoder (the outer loop for the meta-learned models). Unless otherwise stated, all final MLPs use sinusoidal activations. The 3D SRN experiment uses ReLU activations. The inner-loop loss is the squared error averaged over the observed points. Params: shared decoder parameters, excluding the per-instance tokens and the meta-learned token initialization (32-160 values).}
\label{tab:all_exp_details}
\resizebox{\textwidth}{!}{%
\begin{tabular}{l l c c c l c c c l r}
\toprule
\textbf{Domain} & \textbf{Tokens} \((N_t \times d_t)\) & \textbf{Att. Dim} & \textbf{Heads} & \textbf{CA} & \textbf{Token LR / inner step} & \textbf{Net LR} & \textbf{Batch} & \textbf{Epochs} & \textbf{Final MLP} & \textbf{Params} \\
\midrule
1D GP & \(2 \times 8\) & 32 & 8 & 1 & \(10^{-3}\), 150 test steps & \(10^{-4}\) & 4 & 300 & 6 layers, hid. 64 & 32K \\
1D Sparse Wave & \(4 \times 8\) & 64 & 4 & 2 & \(300 \times 3\) steps, \(K = 20\) & \(10^{-3}\) & 32 & 200 & 2 layers, hid. 64 & 61K \\
Black Hole & \(16 \times 8\) & 64 & 4 & 2 & \(10^{3} \times 3\) steps, \(K = 20\) & \(3 \times 10^{-4}\) & 256 & 200 & 2 layers, hid. 64 & 66K \\
Navier-Stokes & \(16 \times 8\) & 64 & 4 & 2 & \(300 \times 5\) steps, \(K = 20\) & \(10^{-3}\) & 32 & 200 & 2 layers, hid. 64 & 66K \\
ERA5 Weather & \(20 \times 8\) & 64 & 4 & 2 & \(10^{3} \times 3\) steps, \(K = 20\) & \(10^{-3}\) & 256 & 200 & 2 layers, hid. 64 & 66K \\
CelebA & \(512 \times 16\), \(512 \times 32\), \(1024 \times 32\) & 256 & 8 & 1 & \(2 \times 10^{-3}\), \(10^{4}\) test steps & \(5 \times 10^{-5}\) & 32 img \(\times\) 8192 px & 1000 & 6 layers, hid. 512 & 1.98-1.99M \\
ImageNette & \(1024 \times 32\), \(1024 \times 64\) & 256 & 8 & 1 & \(2 \times 10^{-3}\), \(10^{4}\) test steps & \(2.5 / 5 \times 10^{-5}\) & 32 img \(\times\) 8192 px & 1000 & 6 layers, hid. 640 / 1024 & 2.91 / 6.86M \\
3D SRN Cars & \(64 \times 32\) & 512 & 8 & 8 & \(10^{-3}\), \(10^{3}\) test steps & \(10^{-3}\) & 4096 rays & 1000 & 8 layers, hid. 512 & $\approx$15M \\
\bottomrule
\end{tabular}
}
\end{table}

\subsection{1D Gaussian Process Functions}

We sample (N=1000) one-dimensional functions from Gaussian processes using either RBF or Matérn kernels. Each function is observed at (M=400) coordinates sampled over the interval ([-2,2]). We use an 80/20 train-test split.

During training, each function is represented by a learnable token set optimized jointly with the shared decoder. At every iteration, we randomly subsample 100 of the 400 coordinates for supervision. Training is performed for 300 epochs with batch size 4. At test time, the decoder parameters are frozen and only the tokens of held-out functions are optimized for 150 steps.

\subsection{Sparse Reconstruction of Continuous fields}
\label{app:sparse}

For the sparse reconstruction experiments (1D Wave, Black Hole, Navier-Stokes, and ERA5), we employ the same meta-learning framework with 3 inner-loop adaptation steps (5 on Navier-Stokes). TNF directly optimizes the token representations on sparse scattered observations, while the grid baseline first interpolates the sparse measurements onto a regular grid before encoding.
Detailed per-domain configurations are summarized in Table~\ref{tab:all_exp_details}.

For all sparse experiments, the decoder consists of coordinate-conditioned cross-attention layers with shared parameters across instances. Observation densities are sampled dynamically during training.

The evaluation protocol, the observation masks and the metrics are described in Appendix~\ref{app:protocol}.

\paragraph{Grid baseline.} The grid baseline shares TNF's decoder, token count and token dimension. The observed values are first interpolated onto the full grid by nearest-neighbor, linear or cubic interpolation; the filled grid is split into as many patches as TNF has tokens, and a three-layer MLP maps each patch to a token of the same dimension. Encoder and decoder are trained end-to-end against the full signal with the same batches of observed points as TNF, and there is no test-time adaptation. The hyperparameters of the nearest-neighbor variant (linear on the 1D wave) are selected with the same validation search as for TNF, and the other interpolants use the settings of Table~\ref{tab:all_exp_details}.

\paragraph{Per-instance SIREN.} A SIREN~\citep{DBLP:journals/corr/abs-2006-09661} is fitted from scratch to the observed points of every test instance (Adam, full batch, MSE on the observations, the initialization of its authors) and evaluated on the full grid; it has no training set and no shared prior. Width (64-256), depth (3-5), $\omega_0$ (3-30), learning rate ($10^{-4}$-$10^{-3}$) and the number of steps (500-5000) were chosen per dataset and density by the validation MSE on 100 validation instances, giving 4K-199K parameters per instance.

Table~\ref{tab:sparse_results} lists the values of Figure~\ref{fig:sparse_barplots} with their standard deviation over seeds, together with TNF evaluated with the 3 adaptation steps of training.

\begin{table}[t]

\centering
\scriptsize
\setlength{\tabcolsep}{3pt}
\caption{Sparse reconstruction: test MSE on the full grid (normalized units; ERA5: mean over its four variables), mean $\pm$ standard deviation over three training seeds (SIREN: three fitting seeds), 1000 test instances per dataset, at 100 to 5\% observed points. Bold: lowest mean per column. TNF, $K = 20$ is the configuration of Figure~\ref{fig:sparse_barplots}; TNF, $K = 3$ adapts the tokens with the 3 steps of training.}
\label{tab:sparse_results}
\resizebox{\textwidth}{!}{%
\begin{tabular}{lccccc}
\toprule
method & 100\% & 50\% & 20\% & 10\% & 5\% \\
\midrule
\multicolumn{6}{l}{\textit{1D wave}} \\
TNF, K = 20 & $(3.69 \pm 1.08)\cdot 10^{-3}$ & $(4.08 \pm 1.14)\cdot 10^{-3}$ & $(8.43 \pm 1.74)\cdot 10^{-3}$ & {\boldmath $(2.00 \pm 0.17)\cdot 10^{-2}$} & {\boldmath $(3.61 \pm 0.12)\cdot 10^{-2}$} \\
grid, nearest fill & $(1.43 \pm 0.05)\cdot 10^{-2}$ & $(1.46 \pm 0.05)\cdot 10^{-2}$ & $(1.96 \pm 0.01)\cdot 10^{-2}$ & $(3.36 \pm 0.01)\cdot 10^{-2}$ & $(5.20 \pm 0.11)\cdot 10^{-2}$ \\
grid, linear fill & $(1.33 \pm 0.07)\cdot 10^{-2}$ & $(1.33 \pm 0.07)\cdot 10^{-2}$ & $(1.79 \pm 0.06)\cdot 10^{-2}$ & $(3.12 \pm 0.06)\cdot 10^{-2}$ & $(4.62 \pm 0.09)\cdot 10^{-2}$ \\
grid, cubic fill & $(1.41 \pm 0.19)\cdot 10^{-2}$ & $(1.41 \pm 0.19)\cdot 10^{-2}$ & $(1.69 \pm 0.17)\cdot 10^{-2}$ & $(3.32 \pm 0.06)\cdot 10^{-2}$ & $(5.53 \pm 0.06)\cdot 10^{-2}$ \\
SIREN (per instance) & {\boldmath $(7.70 \pm 0.31)\cdot 10^{-7}$} & {\boldmath $(6.14 \pm 0.78)\cdot 10^{-6}$} & {\boldmath $(3.34 \pm 0.01)\cdot 10^{-3}$} & $(2.31 \pm 0.01)\cdot 10^{-2}$ & $(4.52 \pm 0.02)\cdot 10^{-2}$ \\
TNF, K = 3 & $(4.35 \pm 0.90)\cdot 10^{-3}$ & $(5.61 \pm 0.85)\cdot 10^{-3}$ & $(1.12 \pm 0.06)\cdot 10^{-2}$ & $(2.19 \pm 0.03)\cdot 10^{-2}$ & $(3.62 \pm 0.05)\cdot 10^{-2}$ \\ \\
\midrule
\multicolumn{6}{l}{\textit{Black hole}} \\
TNF, K = 20 & $(1.10 \pm 0.10)\cdot 10^{-3}$ & {\boldmath $(1.57 \pm 0.08)\cdot 10^{-3}$} & {\boldmath $(2.86 \pm 0.08)\cdot 10^{-3}$} & {\boldmath $(4.48 \pm 0.07)\cdot 10^{-3}$} & {\boldmath $(6.75 \pm 0.18)\cdot 10^{-3}$} \\
grid, nearest fill & $(2.39 \pm 0.07)\cdot 10^{-3}$ & $(2.76 \pm 0.04)\cdot 10^{-3}$ & $(3.66 \pm 0.03)\cdot 10^{-3}$ & $(5.06 \pm 0.02)\cdot 10^{-3}$ & $(7.32 \pm 0.07)\cdot 10^{-3}$ \\
grid, linear fill & $(2.43 \pm 0.13)\cdot 10^{-3}$ & $(2.74 \pm 0.10)\cdot 10^{-3}$ & $(3.69 \pm 0.07)\cdot 10^{-3}$ & $(5.03 \pm 0.08)\cdot 10^{-3}$ & $(7.17 \pm 0.11)\cdot 10^{-3}$ \\
grid, cubic fill & $(2.53 \pm 0.19)\cdot 10^{-3}$ & $(2.84 \pm 0.15)\cdot 10^{-3}$ & $(3.85 \pm 0.08)\cdot 10^{-3}$ & $(5.36 \pm 0.02)\cdot 10^{-3}$ & $(7.66 \pm 0.07)\cdot 10^{-3}$ \\
SIREN (per instance) & {\boldmath $(2.77 \pm 3.98)\cdot 10^{-13}$} & $(1.63 \pm 0.03)\cdot 10^{-3}$ & $(5.56 \pm 0.01)\cdot 10^{-3}$ & $(8.74 \pm 0.03)\cdot 10^{-3}$ & $(1.23 \pm 0.00)\cdot 10^{-2}$ \\
TNF, K = 3 & $(1.51 \pm 0.11)\cdot 10^{-3}$ & $(1.85 \pm 0.10)\cdot 10^{-3}$ & $(3.01 \pm 0.07)\cdot 10^{-3}$ & $(4.73 \pm 0.07)\cdot 10^{-3}$ & $(7.23 \pm 0.15)\cdot 10^{-3}$ \\ \\
\midrule
\multicolumn{6}{l}{\textit{Navier-Stokes}} \\
TNF, K = 20 & $(4.95 \pm 1.27)\cdot 10^{-6}$ & $(5.13 \pm 1.31)\cdot 10^{-6}$ & {\boldmath $(5.83 \pm 1.47)\cdot 10^{-6}$} & {\boldmath $(8.13 \pm 1.82)\cdot 10^{-6}$} & {\boldmath $(2.79 \pm 0.67)\cdot 10^{-5}$} \\
grid, nearest fill & $(4.29 \pm 0.23)\cdot 10^{-5}$ & $(5.99 \pm 0.24)\cdot 10^{-5}$ & $(2.47 \pm 0.04)\cdot 10^{-4}$ & $(1.06 \pm 0.02)\cdot 10^{-3}$ & $(3.99 \pm 0.01)\cdot 10^{-3}$ \\
grid, linear fill & $(7.50 \pm 1.22)\cdot 10^{-5}$ & $(5.12 \pm 0.92)\cdot 10^{-5}$ & $(2.00 \pm 0.33)\cdot 10^{-4}$ & $(1.15 \pm 0.13)\cdot 10^{-3}$ & $(4.57 \pm 0.31)\cdot 10^{-3}$ \\
grid, cubic fill & $(3.39 \pm 0.64)\cdot 10^{-5}$ & $(3.38 \pm 0.69)\cdot 10^{-5}$ & $(7.01 \pm 0.89)\cdot 10^{-5}$ & $(4.20 \pm 0.36)\cdot 10^{-4}$ & $(2.39 \pm 0.12)\cdot 10^{-3}$ \\
SIREN (per instance) & {\boldmath $(1.38 \pm 0.01)\cdot 10^{-15}$} & {\boldmath $(1.24 \pm 0.02)\cdot 10^{-6}$} & $(1.18 \pm 0.20)\cdot 10^{-5}$ & $(6.35 \pm 0.02)\cdot 10^{-5}$ & $(6.04 \pm 0.15)\cdot 10^{-4}$ \\
TNF, K = 3 & $(7.26 \pm 3.49)\cdot 10^{-6}$ & $(1.07 \pm 0.46)\cdot 10^{-5}$ & $(4.60 \pm 0.71)\cdot 10^{-5}$ & $(2.66 \pm 0.15)\cdot 10^{-4}$ & $(1.45 \pm 0.06)\cdot 10^{-3}$ \\ \\
\midrule
\multicolumn{6}{l}{\textit{ERA5}} \\
TNF, K = 20 & $(5.37 \pm 0.15)\cdot 10^{-3}$ & $(5.52 \pm 0.13)\cdot 10^{-3}$ & {\boldmath $(6.13 \pm 0.13)\cdot 10^{-3}$} & {\boldmath $(7.49 \pm 0.06)\cdot 10^{-3}$} & {\boldmath $(1.16 \pm 0.02)\cdot 10^{-2}$} \\
grid, nearest fill & $(1.02 \pm 0.05)\cdot 10^{-2}$ & $(1.05 \pm 0.05)\cdot 10^{-2}$ & $(1.14 \pm 0.06)\cdot 10^{-2}$ & $(1.34 \pm 0.05)\cdot 10^{-2}$ & $(1.81 \pm 0.03)\cdot 10^{-2}$ \\
grid, linear fill & $(1.36 \pm 0.04)\cdot 10^{-2}$ & $(1.37 \pm 0.04)\cdot 10^{-2}$ & $(1.42 \pm 0.04)\cdot 10^{-2}$ & $(1.57 \pm 0.04)\cdot 10^{-2}$ & $(1.97 \pm 0.05)\cdot 10^{-2}$ \\
grid, cubic fill & $(1.32 \pm 0.12)\cdot 10^{-2}$ & $(1.33 \pm 0.12)\cdot 10^{-2}$ & $(1.39 \pm 0.12)\cdot 10^{-2}$ & $(1.56 \pm 0.12)\cdot 10^{-2}$ & $(1.97 \pm 0.10)\cdot 10^{-2}$ \\
SIREN (per instance) & {\boldmath $(6.26 \pm 0.55)\cdot 10^{-7}$} & {\boldmath $(9.84 \pm 0.02)\cdot 10^{-4}$} & $(6.28 \pm 0.03)\cdot 10^{-3}$ & $(1.95 \pm 0.01)\cdot 10^{-2}$ & $(3.76 \pm 0.01)\cdot 10^{-2}$ \\
TNF, K = 3 & $(6.64 \pm 0.33)\cdot 10^{-3}$ & $(6.89 \pm 0.32)\cdot 10^{-3}$ & $(7.74 \pm 0.31)\cdot 10^{-3}$ & $(9.74 \pm 0.33)\cdot 10^{-3}$ & $(1.55 \pm 0.03)\cdot 10^{-2}$ \\ \\
\bottomrule
\end{tabular}
}
\end{table}

\begin{figure}[t]

\centering
    \includegraphics[width=\linewidth]{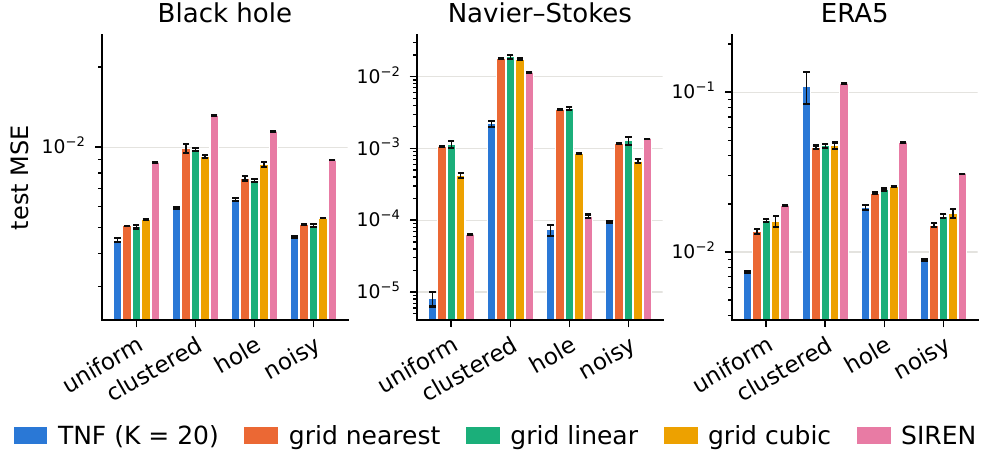}
  \caption{Robustness to the observation pattern: test MSE (log scale) with 10\% of the points observed uniformly, in three spatial clusters, everywhere except a rectangular hole covering 25\% of the domain, or uniformly with noise of standard deviation $0.1\,\sigma_y$ added to the observed values. Same methods, test instances and seeds as Figure~\ref{fig:sparse_barplots}, for black hole, Navier-Stokes and ERA5 (mean over its four variables); error bars: standard deviation over seeds.}
  \label{fig:sparse_patterns}
\end{figure}

\paragraph{Observation patterns.} Figure~\ref{fig:sparse_patterns} evaluates the same models at 10\% observed points under four observation patterns: uniformly random points, points concentrated in three spatial clusters, all points except a rectangular hole covering 25\% of the domain, and uniformly random points with Gaussian noise of standard deviation $0.1\,\sigma_y$ added to the observed values (the error is always measured against the clean signal). TNF is the most accurate method in 11 of the 12 pattern-dataset combinations, by $1.1$-$7\times$ over the next best method; the exception is ERA5 with clustered observations, where the nearest-neighbor grid baseline reaches an MSE of 0.045 against 0.11 for TNF.

\begin{figure}[t]

\centering
    \includegraphics[width=\linewidth]{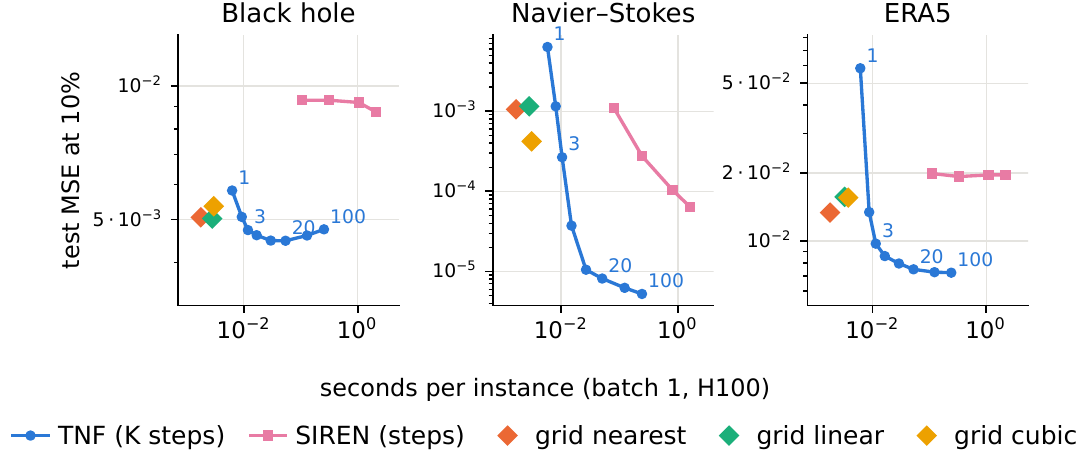}
  \caption{Accuracy against test-time cost at 10\% observed points: test MSE against wall-clock seconds per instance from the observations to the full-grid prediction (batch 1, idle NVIDIA H100, fp32, median over 100 instances). TNF: one curve over the number $K$ of test-time adaptation steps (labels); SIREN: one curve over the number of fitting steps; grid baseline: one point per interpolant (the linear and cubic interpolation run on the CPU).}
  \label{fig:sparse_cost}
\end{figure}

\paragraph{Accuracy against test-time cost.} Figure~\ref{fig:sparse_cost} reports, at 10\% observed points, the test MSE against the wall-clock time per instance from the observations to the full-grid prediction (batch size 1, an idle NVIDIA H100, fp32, median over 100 instances). TNF is evaluated with $K = 1$ to 100 test-time adaptation steps, SIREN with 100 to 2000 fitting steps, and the grid baseline with its three interpolants. TNF passes the best grid interpolant after 3 adaptation steps, i.e.\ at 10-12\,ms per instance, whereas the per-instance SIREN needs 0.5-2.8\,s per instance at its selected setting and remains less accurate than TNF with $K = 20$ on all three datasets. The error of TNF keeps decreasing up to $K = 20$ on black hole and up to $K = 100$ on Navier-Stokes and ERA5. The peak GPU memory (peak allocated, fp32) at test time with batch size 1 is 84-95\,MB for TNF with $K = 20$, 36-37\,MB for the grid baseline and 66-71\,MB for a SIREN fit, and 140-178\,MB for the TNF posterior sampler with 32 samples, against 0.22-0.32\,GB for the ANP, 40\,MB for TNP-D and 34-56\,MB for the GP. A TNF training step takes 1.4\,GB on Navier-Stokes (batch 32) to 11.7\,GB on ERA5 (batch 256), against 0.2-2.1\,GB for the grid baseline, since the outer gradient keeps the graph of the inner adaptation steps.

\subsection{Posterior Sampling over Tokens}
\label{app:posterior}

The token prior is a flow-matching model over the $16 \times 8$ (black hole, Navier-Stokes) or $20 \times 8$ (ERA5) tokens of the training signals, obtained with the deterministic decoder of Section~\ref{sec:experiments} and 50 adaptation steps on the full signal. The posterior over the tokens of a test instance is sampled by guiding the flow: the probability-flow ODE is integrated from noise to tokens, and each step is corrected by the gradient of the Gaussian likelihood of the observations through the frozen decoder. Where the observations are sparse (on ERA5 at every density, on Navier-Stokes at 5\% and below), the likelihood updates are applied in an annealed scheme with re-noising between them~\citep{zhang2024daps}: the flow predicts the clean tokens from the current noisy state, a few Langevin steps move them under the likelihood, and the result is re-noised to the next lower noise level. The sampler variant, its step sizes and the likelihood scale $\sigma$ are selected per dataset and density on the validation instances, as is the decoder-noise term of the predictive distribution (Appendix~\ref{app:protocol}). This selection concerns only the sampling procedure: the decoder and the prior are trained once per dataset, and the guidance is set per density because its strength depends on the number of observed points. The sampler is selected once, among about 40 to 100 configurations evaluated on 250 validation instances without any training, and is then fixed for all test instances. The baselines have no such test-time settings, and each is a single model per dataset for all densities, selected among 3 kernels (GP), 7-8 learning-rate and width settings (ANP), or 6 settings compared on Navier-Stokes (TNP-D), where each setting is a separately trained model. The GP uses an RBF or Mat\'ern 3/2 kernel with a length scale per input dimension and a signal and a noise variance (one pair per variable on ERA5), fitted once per dataset by maximizing the marginal likelihood on 200 training instances at 10\% density; the kernel per dataset is the one with the lowest validation CRPS. The ANP (latent and deterministic paths with self- and cross-attention, 430K parameters) and TNP-D (four transformer layers, 634K parameters) are trained on the training split with context sizes drawn uniformly between 4 observed points and the full grid (for TNF, from 50 points), a heteroscedastic Gaussian likelihood whose standard deviation is bounded below by 0.001, Adam with a cosine schedule for 40{,}000 steps of batch 256, and three training seeds; the checkpoint with the lowest validation error is evaluated.

Tables~\ref{tab:prob_crps}-\ref{tab:prob_cov} list the CRPS, the posterior-mean MSE and the 90\% coverage per dataset and density.

\begin{table}

\centering
\scriptsize
\setlength{\tabcolsep}{1.5pt}
\caption{Test CRPS per point (main metric; lower is better) at 10 to 1\% uniformly observed points, 1000 test instances per dataset, uniform masks; mean $\pm$ standard deviation over three seeds. Bold: best per column.}
\label{tab:prob_crps}
\begin{tabular}{llcccc}
\toprule
dataset & method & 10\% & 5\% & 2\% & 1\% \\
\midrule
Black hole & TNF & {\boldmath $(2.10\pm0.04)\cdot 10^{-2}$} & {\boldmath $(2.46\pm0.02)\cdot 10^{-2}$} & {\boldmath $(3.05\pm0.01)\cdot 10^{-2}$} & {\boldmath $(3.51\pm0.00)\cdot 10^{-2}$} \\
 & GP & $(4.17\pm0.00)\cdot 10^{-2}$ & $(5.02\pm0.00)\cdot 10^{-2}$ & $(6.05\pm0.00)\cdot 10^{-2}$ & $(6.79\pm0.00)\cdot 10^{-2}$ \\
 & ANP & $(2.31\pm0.02)\cdot 10^{-2}$ & $(2.93\pm0.01)\cdot 10^{-2}$ & $(3.63\pm0.04)\cdot 10^{-2}$ & $(4.07\pm0.07)\cdot 10^{-2}$ \\
 & TNP-D & $(2.25\pm0.10)\cdot 10^{-2}$ & $(2.78\pm0.10)\cdot 10^{-2}$ & $(3.42\pm0.09)\cdot 10^{-2}$ & $(3.84\pm0.09)\cdot 10^{-2}$ \\
\midrule
Navier-Stokes & TNF & $(1.28\pm0.11)\cdot 10^{-3}$ & {\boldmath $(1.40\pm0.17)\cdot 10^{-3}$} & {\boldmath $(2.05\pm0.22)\cdot 10^{-3}$} & {\boldmath $(3.84\pm0.03)\cdot 10^{-2}$} \\
 & GP & {\boldmath $(5.47\pm0.00)\cdot 10^{-4}$} & $(3.37\pm0.00)\cdot 10^{-3}$ & $(4.05\pm0.00)\cdot 10^{-2}$ & $(1.05\pm0.00)\cdot 10^{-1}$ \\
 & ANP & $(1.46\pm0.06)\cdot 10^{-2}$ & $(2.92\pm0.04)\cdot 10^{-2}$ & $(6.31\pm0.19)\cdot 10^{-2}$ & $(9.83\pm0.33)\cdot 10^{-2}$ \\
 & TNP-D & $(3.86\pm0.11)\cdot 10^{-3}$ & $(1.15\pm0.07)\cdot 10^{-2}$ & $(4.36\pm0.30)\cdot 10^{-2}$ & $(8.40\pm0.19)\cdot 10^{-2}$ \\
\midrule
ERA5 & TNF & $(3.91\pm0.04)\cdot 10^{-2}$ & {\boldmath $(4.37\pm0.03)\cdot 10^{-2}$} & {\boldmath $(5.52\pm0.03)\cdot 10^{-2}$} & {\boldmath $(7.00\pm0.03)\cdot 10^{-2}$} \\
 & GP & $(4.92\pm0.00)\cdot 10^{-2}$ & $(7.50\pm0.00)\cdot 10^{-2}$ & $(1.19\pm0.00)\cdot 10^{-1}$ & $(1.66\pm0.00)\cdot 10^{-1}$ \\
 & ANP & $(3.38\pm0.02)\cdot 10^{-2}$ & $(4.76\pm0.03)\cdot 10^{-2}$ & $(7.40\pm0.12)\cdot 10^{-2}$ & $(1.04\pm0.03)\cdot 10^{-1}$ \\
 & TNP-D & {\boldmath $(3.03\pm0.02)\cdot 10^{-2}$} & $(4.59\pm0.17)\cdot 10^{-2}$ & $(8.60\pm1.01)\cdot 10^{-2}$ & $(1.42\pm0.23)\cdot 10^{-1}$ \\
\bottomrule
\end{tabular}

\end{table}

\begin{table}[htbp]

\centering
\scriptsize
\setlength{\tabcolsep}{1.5pt}
\caption{Test posterior-mean MSE on the full grid (TNF (det.): the deterministic reconstruction with $K = 20$ adaptation steps, for reference) at 10 to 1\% uniformly observed points, 1000 test instances per dataset, uniform masks; mean $\pm$ standard deviation over three seeds. Bold: best per column.}
\label{tab:prob_mse}
\begin{tabular}{llcccc}
\toprule
dataset & method & 10\% & 5\% & 2\% & 1\% \\
\midrule
Black hole & TNF & {\boldmath $(3.13\pm0.05)\cdot 10^{-3}$} & {\boldmath $(4.47\pm0.02)\cdot 10^{-3}$} & {\boldmath $(6.89\pm0.01)\cdot 10^{-3}$} & {\boldmath $(8.80\pm0.02)\cdot 10^{-3}$} \\
 & GP & $(7.44\pm0.00)\cdot 10^{-3}$ & $(1.05\pm0.00)\cdot 10^{-2}$ & $(1.49\pm0.00)\cdot 10^{-2}$ & $(1.83\pm0.00)\cdot 10^{-2}$ \\
 & ANP & $(4.85\pm0.12)\cdot 10^{-3}$ & $(6.75\pm0.13)\cdot 10^{-3}$ & $(9.26\pm0.29)\cdot 10^{-3}$ & $(1.09\pm0.05)\cdot 10^{-2}$ \\
 & TNP-D & $(5.00\pm0.38)\cdot 10^{-3}$ & $(6.67\pm0.44)\cdot 10^{-3}$ & $(8.93\pm0.46)\cdot 10^{-3}$ & $(1.03\pm0.05)\cdot 10^{-2}$ \\
 & TNF (det.) & $(4.48\pm0.07)\cdot 10^{-3}$ & $(6.75\pm0.18)\cdot 10^{-3}$ & $(1.14\pm0.05)\cdot 10^{-2}$ & $(1.64\pm0.18)\cdot 10^{-2}$ \\
\midrule
Navier-Stokes & TNF & {\boldmath $(5.04\pm1.04)\cdot 10^{-6}$} & {\boldmath $(6.44\pm1.64)\cdot 10^{-6}$} & {\boldmath $(2.35\pm0.55)\cdot 10^{-5}$} & {\boldmath $(7.68\pm0.04)\cdot 10^{-3}$} \\
 & GP & $(6.08\pm0.00)\cdot 10^{-6}$ & $(1.74\pm0.00)\cdot 10^{-4}$ & $(1.05\pm0.00)\cdot 10^{-2}$ & $(4.58\pm0.00)\cdot 10^{-2}$ \\
 & ANP & $(7.28\pm0.45)\cdot 10^{-4}$ & $(2.98\pm0.11)\cdot 10^{-3}$ & $(1.37\pm0.12)\cdot 10^{-2}$ & $(3.19\pm0.25)\cdot 10^{-2}$ \\
 & TNP-D & $(6.00\pm0.29)\cdot 10^{-5}$ & $(6.08\pm0.94)\cdot 10^{-4}$ & $(8.24\pm1.06)\cdot 10^{-3}$ & $(2.60\pm0.10)\cdot 10^{-2}$ \\
 & TNF (det.) & $(8.13\pm1.82)\cdot 10^{-6}$ & $(2.79\pm0.67)\cdot 10^{-5}$ & $(1.33\pm0.08)\cdot 10^{-3}$ & $(1.54\pm0.04)\cdot 10^{-2}$ \\
\midrule
ERA5 & TNF & $(6.83\pm0.13)\cdot 10^{-3}$ & {\boldmath $(8.59\pm0.10)\cdot 10^{-3}$} & {\boldmath $(1.41\pm0.02)\cdot 10^{-2}$} & {\boldmath $(2.29\pm0.02)\cdot 10^{-2}$} \\
 & GP & $(1.45\pm0.00)\cdot 10^{-2}$ & $(3.18\pm0.00)\cdot 10^{-2}$ & $(7.29\pm0.00)\cdot 10^{-2}$ & $(1.33\pm0.00)\cdot 10^{-1}$ \\
 & ANP & $(5.99\pm0.09)\cdot 10^{-3}$ & $(1.10\pm0.01)\cdot 10^{-2}$ & $(2.43\pm0.01)\cdot 10^{-2}$ & $(4.45\pm0.08)\cdot 10^{-2}$ \\
 & TNP-D & {\boldmath $(5.05\pm0.04)\cdot 10^{-3}$} & $(1.04\pm0.03)\cdot 10^{-2}$ & $(2.59\pm0.16)\cdot 10^{-2}$ & $(4.97\pm0.47)\cdot 10^{-2}$ \\
 & TNF (det.) & $(7.49\pm0.06)\cdot 10^{-3}$ & $(1.16\pm0.02)\cdot 10^{-2}$ & $(4.27\pm0.57)\cdot 10^{-2}$ & $(1.63\pm0.26)\cdot 10^{-1}$ \\
\bottomrule
\end{tabular}

\end{table}

\begin{table}[htbp]

\centering
\scriptsize
\setlength{\tabcolsep}{1.5pt}
\caption{Test coverage of the central 90\% interval (best = closest to 0.90) at 10 to 1\% uniformly observed points, 1000 test instances per dataset, uniform masks; mean $\pm$ standard deviation over three seeds. Bold: best per column.}
\label{tab:prob_cov}
\begin{tabular}{llcccc}
\toprule
dataset & method & 10\% & 5\% & 2\% & 1\% \\
\midrule
Black hole & TNF & $0.83\pm0.01$ & $0.83\pm0.01$ & {\boldmath $0.88\pm0.00$} & $0.87\pm0.00$ \\
 & GP & {\boldmath $0.94\pm0.00$} & {\boldmath $0.93\pm0.00$} & $0.93\pm0.00$ & {\boldmath $0.92\pm0.00$} \\
 & ANP & $0.96\pm0.00$ & $0.96\pm0.00$ & $0.95\pm0.00$ & $0.94\pm0.00$ \\
 & TNP-D & $0.95\pm0.01$ & $0.95\pm0.01$ & $0.94\pm0.01$ & $0.94\pm0.01$ \\
\midrule
Navier-Stokes & TNF & $0.95\pm0.00$ & $0.92\pm0.00$ & $0.84\pm0.00$ & $0.97\pm0.00$ \\
 & GP & $1.00\pm0.00$ & $0.96\pm0.00$ & $0.85\pm0.00$ & $0.85\pm0.00$ \\
 & ANP & {\boldmath $0.91\pm0.01$} & {\boldmath $0.90\pm0.01$} & $0.88\pm0.00$ & {\boldmath $0.87\pm0.01$} \\
 & TNP-D & $0.87\pm0.02$ & $0.91\pm0.01$ & {\boldmath $0.91\pm0.01$} & $0.86\pm0.02$ \\
\midrule
ERA5 & TNF & $0.92\pm0.00$ & $0.88\pm0.00$ & $0.84\pm0.00$ & $0.83\pm0.00$ \\
 & GP & $0.92\pm0.00$ & {\boldmath $0.92\pm0.00$} & $0.93\pm0.00$ & $0.92\pm0.00$ \\
 & ANP & {\boldmath $0.88\pm0.01$} & $0.85\pm0.01$ & $0.81\pm0.01$ & $0.79\pm0.02$ \\
 & TNP-D & $0.85\pm0.02$ & $0.86\pm0.01$ & {\boldmath $0.89\pm0.02$} & {\boldmath $0.92\pm0.02$} \\
\bottomrule
\end{tabular}

\end{table}

\subsection{2D Image Modeling}
\label{appendix_2d_image_modeling}

CelebA and ImageNette images are center-cropped and resized to ($178 \times 178$) RGB images.
Detailed architectural and optimization settings are summarized in Table~\ref{tab:all_exp_details}. Both optimizers use exponential decay with factor 0.999.

\paragraph{Data.} CelebA: the aligned images center-cropped to $178 \times 178$; 10{,}000 training, 100 validation and 100 test images drawn at random from the aligned images and pairwise disjoint. ImageNette: the 9{,}469 official training images, center-cropped and resized to $178 \times 178$, with 100 validation and 100 test images drawn from the official validation split. Every method is trained and evaluated on exactly these images; the validation images serve every model, learning-rate and checkpoint choice, and the test images only the reported numbers.

\paragraph{Model and training.} The image decoder has one cross-attention layer (attention dimension 256, 8 heads) between the queries, sine-encoded pixel coordinates, and the tokens, followed by a SIREN color head with 6 hidden layers of width 512 on CelebA and 640 / 1024 on ImageNette ($1024 \times 32$ / $1024 \times 64$ tokens); it has 1.98-1.99M parameters on CelebA and 2.91M / 6.86M on ImageNette. Tokens and decoder are trained jointly with Adam on the MSE of 8{,}192 random pixels per image, 32 images per batch, for 1{,}000 epochs, with learning rates $2 \times 10^{-3}$ for the tokens and $5 \times 10^{-5}$ for the decoder after a 10-epoch warm-up, gradient-norm clipping at 1.0, and exponential decay of both rates by 0.999 per epoch (ImageNette $1024 \times 32$: decoder learning rate $2.5 \times 10^{-5}$ and clipping at 0.5); the checkpoint is chosen by the validation PSNR.

\paragraph{Test-time optimization.} The tokens of a test image start from the shared initialization and are optimized with the decoder frozen by plain gradient descent on 8{,}192 random pixels per step. For every representation size and step budget the step size is the one with the best PSNR on the 100 validation images from a factor-2 grid; from 1{,}000 steps on it decays geometrically over the budget of $K$ steps, $\eta_k = \eta_0 \gamma^{k/K}$, with $\eta_0$ and $\gamma$ chosen on the same images (typically $\eta_0$ two to four times the best constant step and $\gamma = 1/4$). Table~\ref{tab:imgsteps} gives the test PSNR of this procedure at each budget; these are the TNF curves of Figure~\ref{fig:results_recon}. Over three training seeds, CelebA $512 \times 16$ reaches $37.59 \pm 0.15$\,dB after 10{,}000 steps; the other image configurations and the baselines are single training runs, all evaluated on the same 100 test images.

\begin{table}[t]

\centering
\footnotesize
\setlength{\tabcolsep}{5pt}
\caption{Test PSNR (dB) of the test-time optimization against the number of steps, with the step size and its decay chosen on the validation images for each budget.}
\label{tab:imgsteps}
\begin{tabular}{lrrrrr}
\toprule
configuration & 1{,}000 & 2{,}000 & 3{,}000 & 5{,}000 & 10{,}000 \\
\midrule
CelebA 512$\times$16 & 34.90 & 35.93 & 36.43 & 37.04 & 37.76 \\
CelebA 512$\times$32 & 38.64 & 39.92 & 40.53 & 41.22 & 41.95 \\
CelebA 1024$\times$32 & 42.32 & 43.92 & 44.86 & 45.89 & 47.07 \\
ImageNette 1024$\times$32 & 37.48 & 39.06 & 39.86 & 40.77 & 41.77 \\
ImageNette 1024$\times$64 & 39.52 & 41.48 & 42.49 & 43.60 & 44.89 \\
\bottomrule
\end{tabular}
\end{table}

\paragraph{Baselines.} All baselines are trained with their authors' code and configuration on our training images and evaluated feed-forward with their own evaluation code on the same 100 test images. IPC and TransINR (the public IPC code, which also implements TransINR): 300 epochs on CelebA and 1{,}000 on ImageNette, batch 16, learning rate $10^{-4}$; IPC is also trained at 8K, 16K and 32K representation values on CelebA (32K on ImageNette) by reducing its number of weight groups. ANR (public code, the authors' $178 \times 178$ configuration): 200{,}000 steps, evaluated as in the authors' evaluation scripts; the smaller sizes reduce its token length. Learned Init (the MAML learned initialization implemented in the IPC code): 300 epochs on CelebA and the released 800-epoch schedule on ImageNette, stopped at epoch 460 when the validation PSNR no longer improved, with 2 inner steps at test time; all of its 262{,}912 INR weights are its representation.

\paragraph{Cost.} Table~\ref{tab:imgcost} lists the training time, the per-image adaptation time of TNF and the decoding latency of every method, measured at batch size 1 on an idle NVIDIA H100 in fp32; the curves of Figure~\ref{fig:results_recon} were timed with TensorFloat-32 matrix multiplication, which shortens a step by 30-50\%. The peak GPU memory is the peak allocated memory of one training step at the training batch and of the test-time fitting and full decode of one image. At test time TNF needs 0.6-1.1\,GB, against 0.26-0.89\,GB for the encoders; in training it keeps the tokens of all training images and their optimizer states on the GPU and needs 20-42\,GB at 32 images of 8{,}192 pixels per step.

\begin{table}[t]

\centering
\scriptsize
\setlength{\tabcolsep}{3pt}
\caption{Image-domain cost: parameters of the shared model, representation values per image, training time (wall-clock GPU-hours on one H100), adaptation seconds per image at 100 / 1{,}000 / 10{,}000 test-time steps (Learned Init: its 2 inner steps, decoding included), decoding milliseconds per image (batch 1, idle H100, fp32), and peak GPU memory in GB for one training step / test-time fitting and decoding of one image (training batch: TNF 32 images $\times$ 8{,}192 pixels, IPC, TransINR and Learned Init 16 images, ANR 6 images $\times$ 3 accumulation steps).}
\label{tab:imgcost}
\resizebox{\linewidth}{!}{%
\begin{tabular}{llrrrrrr}
\toprule
method & dataset & parameters & values / image & training GPU-h & adaptation s / image & decode ms & memory GB \\
\midrule
TNF 512$\times$16 & CelebA & 1.98 M & 8,192 & 9.9 & 0.36 / 3.4 / 33.8 & 4.7 & 19.5 / 0.60 \\
TNF 512$\times$32 & CelebA & 1.99 M & 16,384 & 10.1 & 0.36 / 3.4 / 33.9 & 4.7 & 20.4 / 0.60 \\
TNF 1024$\times$32 & CelebA & 1.99 M & 32,768 & 13.1 & 0.42 / 4.0 / 40.0 & 5.8 & 38.8 / 1.10 \\
TNF 1024$\times$32 & ImageNette & 2.91 M & 32,768 & 15.2 & 0.54 / 5.2 / 51.8 & 7.1 & 38.6 / 1.11 \\
TNF 1024$\times$64 & ImageNette & 6.86 M & 65,536 & 26.3 & 0.80 / 7.7 / 76.9 & 12.6 & 42.1 / 1.14 \\
IPC & CelebA / ImageNette & 43.7 M & 65,536 & 6.5 / 20.4 & - & 5.2 / 4.9 & 10.6 / 0.26 \\
TransINR & CelebA / ImageNette & 44.5 M & 66,304 & 8.9 / 20.7 & - & 5.0 / 5.2 & 10.7 / 0.27 \\
ANR & CelebA / ImageNette & 54.8 M & 131,072 & 14.9 / 14.9 & - & 7.4 / 7.7 & 10.5 / 0.89 \\
Learned Init & CelebA / ImageNette & 0.53 M & 262,912 & 12.5 / 18.2 & 2 inner steps: 0.008 & (included) & 16.9 / 0.66 \\
\bottomrule
\end{tabular}}
\end{table}

\subsubsection{DiT for 2D Token Generation}
\label{appendix_2d_image_generation}

In our 2D generative modeling experiment, we train a DiT model~\citep{Peebles2022DiT} with 28 transformer layers, a hidden size of 1152, and 16 attention heads. The model is optimized using AdamW with learning rate ($10^{-4}$). The DiT operates directly in the token space, learning to generate compact token representations which are then decoded into images using the shared TNF decoder.

\begin{figure}[ht]
\centering
\includegraphics[width=1.0\textwidth]{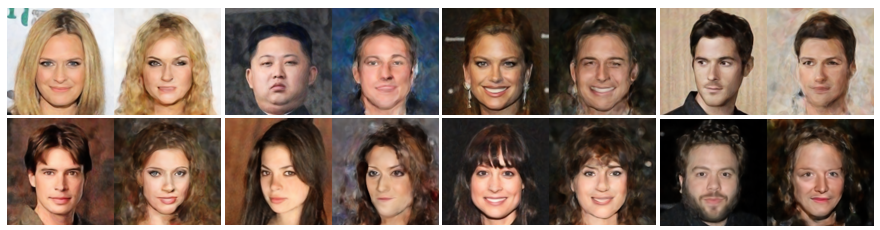}
\caption{Generated token samples (right) and their nearest training-set reconstructions (left). The visual differences suggest that these samples are not copies of their nearest training examples.}
\label{fig:samples_and_closest}
\end{figure}

As shown in Figure~\ref{fig:samples_and_closest}, the generated samples (right) and their nearest reconstructions from the training set (left) exhibit clear visual differences, suggesting that the samples shown are not copies of their nearest training examples.

\subsubsection{Token attention}
\label{appendix_2d_image_toke_spec}
\label{app:tokspec}

\begin{figure}[ht]
\centering
\includegraphics[width=0.9\textwidth]{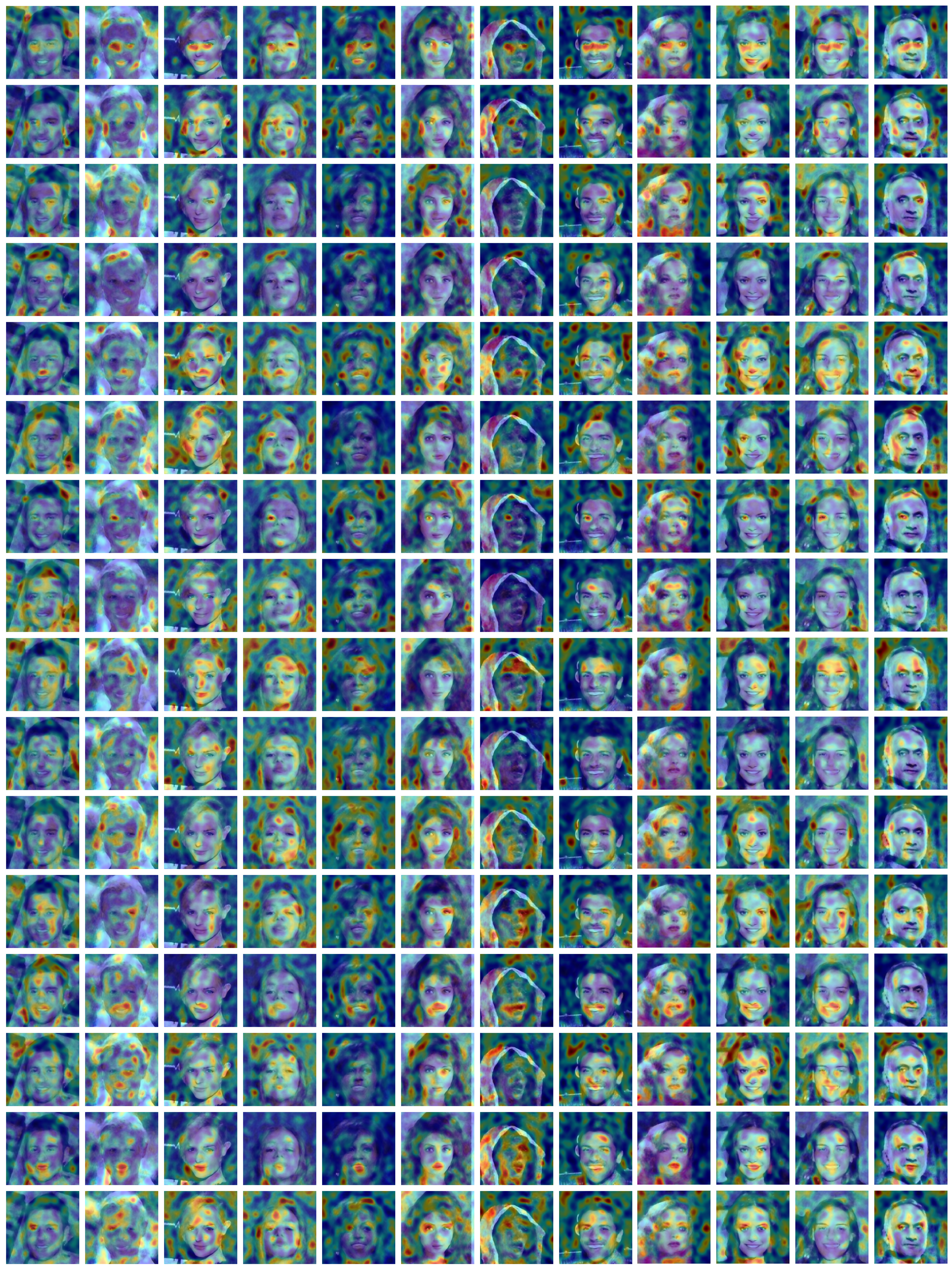}
\caption{Full attention heatmaps for 16 tokens (rows) across 12 test scenes (columns). Each token focuses on similar regions across different images.}
\label{fig:large_heatmap}
\end{figure}

To complement the results shown in the main paper, we visualize the full set of token attention maps. Figure~\ref{fig:large_heatmap} displays the activation heatmaps of 16 tokens (rows) across 12 test scenes (columns), highlighting how each token attends to similar regions across images.

\paragraph{Measures.} For an instance with fitted tokens, the decoder's cross-attention weight of every query point on token $j$ is averaged over heads (and over layers for the two-layer decoders of the scientific models), giving one map $a_{ij}(x)$ per token $j$ and instance $i$ over the pixels or grid points. The mean map $\bar a_j(x)$ is the average of a token's maps over the test instances, and the instance part is $\delta_{ij}(x) = a_{ij}(x) - \bar a_j(x)$. The \emph{instance-dependent share} of Figure~\ref{fig:2d_specialization} is the fraction of the spatial variance of the maps carried by the instance parts, $\sum_{ij}\|\delta_{ij}-\langle\delta_{ij}\rangle_x\|^2 / \sum_{ij}\|a_{ij}-\langle a_{ij}\rangle_x\|^2$; \emph{reproducibility} is the correlation of the instance parts between two independent fits of the same image. On CelebA the reproducibility is 0.84 for the $512 \times 16$ model and 0.90 for the $64 \times 32$ model; on ImageNette ($1024 \times 32$ tokens) the instance-dependent share is 44.1\% and the reproducibility 0.78.

\subsection{3D scene representation modeling}
\label{appendix_3d_reconstruction}

The ShapeNet SRN car dataset provides 3k scenes of cars, each has 250 images from different camera positions split evenly to train and test. The scenes contain RGB images of size \(128 \times 128\). 
During training, we randomly sample a batch of $B=4096$ rays from all training images per step.    
Optimization and architectural settings are summarized in Table~\ref{tab:all_exp_details}. Both optimizers use exponential decay with factor 0.999.

\begin{figure}[t]
    \centering
    \includegraphics[width=1.0\linewidth]{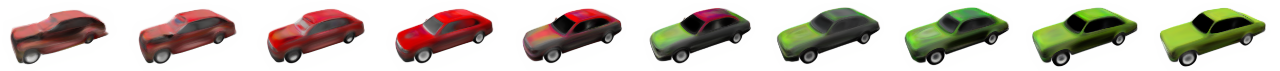}
    \includegraphics[width=1.0\linewidth]{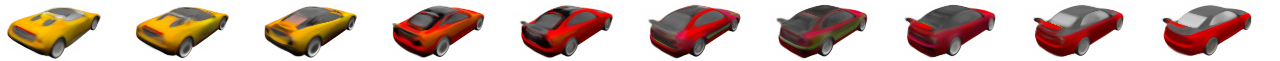}
    \caption{Linear interpolation in token space between two scenes. Shown are two examples (rows) from different viewpoints; in each, the scene on the left smoothly transitions through 10 interpolation steps into a different scene on the right, with gradual changes in geometry and appearance.}
\label{fig:3dinterp}
\end{figure}

\paragraph{Token interpolation.} To analyze the structure of the learned token space, we interpolate linearly between the token sets of two different scenes. Figure~\ref{fig:3dinterp} shows that the resulting renderings exhibit smooth transitions in both geometry and appearance, suggesting that the learned token space forms a continuous representation manifold.

\subsubsection{DiT for 3D Token Generation.}
\label{appendix_3d_generation}
\begin{figure}
\centering
\includegraphics[width=0.7\textwidth]{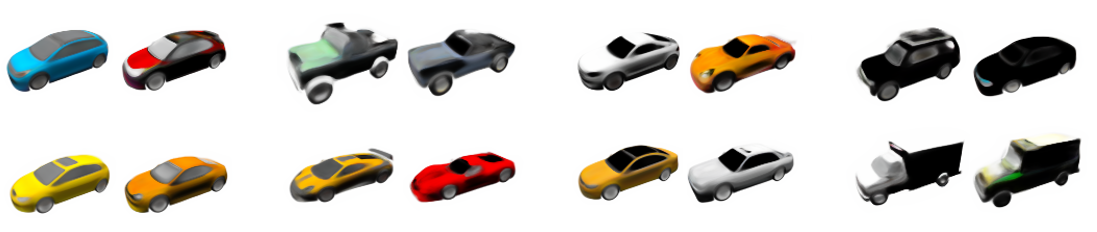}
\caption{Generated token samples (right) and their nearest training-set neighbors (left). The visual differences suggest that these samples are not copies of their nearest training examples.}
\label{fig:3dsamples_and_closest}
\end{figure}

For 3D generative modeling, we use the same DiT framework as in 2D but with 12 transformer layers, a hidden size of 768, and 12 attention heads. The model is trained directly in the token space to generate compact 3D scene tokens, which are decoded by our shared decoder. Figure~\ref{fig:3dsamples_and_closest} compares generated samples with their nearest neighbors in the training set, measured in token space. While neighbors share coarse similarities, clear geometric and appearance differences remain, suggesting that the scenes shown are not copies of their nearest training scenes.

\end{document}